\documentclass[10pt,journal]{IEEEtran}
\usepackage{cite}
\usepackage{microtype}
\usepackage{graphicx}
\usepackage[caption=false,font=footnotesize]{subfig}
\usepackage{booktabs,multirow,xcolor}
\usepackage{amsmath,amssymb,mathtools,amsthm,bm,nicefrac}
\usepackage{tikz}
\usetikzlibrary{arrows.meta,positioning,fit,calc}
\usepackage{algorithm,algorithmic}
\usepackage{enumitem}
\usepackage{refcount}
\usepackage[hidelinks]{hyperref}
\usepackage[capitalize,noabbrev]{cleveref}

\theoremstyle{plain}
\newtheorem{theorem}{Theorem}
\newtheorem{proposition}{Proposition}

\newtheorem{corollary}{Corollary}
\theoremstyle{definition}
\newtheorem{definition}{Definition}
\newtheorem{assumption}{Assumption}
\theoremstyle{remark}
\newtheorem{remark}{Remark}
\crefname{assumption}{Assumption}{Assumptions}
\Crefname{assumption}{Assumption}{Assumptions}
\crefname{figure}{Fig.}{Figs.}
\Crefname{figure}{Figure}{Figures}
\crefformat{equation}{(#2#1#3)}
\Crefformat{equation}{(#2#1#3)}
\crefrangeformat{equation}{(#3#1#4) to~(#5#2#6)}
\crefmultiformat{equation}{(#2#1#3)}{ and~(#2#1#3)}{, (#2#1#3)}{, and~(#2#1#3)}

\newcommand{\method}{SeRC}
\newcommand{\methodlong}{session-level risk control}
\providecommand{\E}{}\renewcommand{\E}{\mathbb{E}}
\newcommand{\Prob}{\mathbb{P}}
\newcommand{\ind}[1]{\mathbb{1}\{#1\}}

\newcommand{\intent}{\theta}
\newcommand{\intentlaw}{\varPi}
\newcommand{\score}{S}
\newcommand{\corr}{C}
\newcommand{\accept}{D}
\newcommand{\horizon}{M}
\newcommand{\stoptime}{\tau}
\newcommand{\Lm}[1]{L_{#1}}
\newcommand{\Rm}[1]{R_{#1}}
\newcommand{\Am}[1]{A_{#1}}
\newcommand{\Fr}{F}
\newcommand{\lamone}{\lambda_{1}}
\newcommand{\lamrest}{\lambda_{\mathrm{r}}}
\newcommand{\Icur}{\mathcal{I}_{\mathrm{cur}}}
\newcommand{\Ihist}{\mathcal{I}_{\mathrm{hist}}}
\newcommand{\post}{q}
\newcommand{\ncal}{n}
\newcommand{\level}{\alpha}
\newcommand{\conf}{\delta}
\newcommand{\acc}{a}
\newcommand{\wrong}{b}
\newcommand{\cerr}{e}
\newcommand{\rhoacc}{\rho_{\mathrm{acc}}}

\newcommand{\Dg}{\mathcal{D}}

\begin{document}

\title{Whose Risk Is It? Session-Level Risk Control\\ for Selective Answering When Users\\ Rephrase After a Refusal}
\author{Zhongliang~Guo,
        Yan~Lin,
        Yifei~Qian,
        Chun Tong Lei,
        Shuai Zhao,
        and~Chun Pong Lau
\thanks{Zhongliang Guo is with the School of Natural and Computing Sciences, University of Aberdeen, Aberdeen, U.K. (email: guo\_zhongliang@hotmail.com).}%
\thanks{Yan Lin is with the School of Computing, Newcastle University, Newcastle upon Tyne, U.K. (email: y.lin64@ncl.ac.uk).}%
\thanks{Yifei Qian is with the School of Computer Science, University of Nottingham, Nottingham, U.K. (email: yifei.qian1@nottingham.ac.uk).}
\thanks{Chun Tong Lei and Chun Pong Lau are with the Department of Data Science, City University of Hong Kong, Hong Kong, China (email: ctlei2-c@my.cityu.edu.hk, cplau27@cityu.edu.hk).}
\thanks{Shuai Zhao is with the College of Computing and Data Science, Nanyang Technological University, Singapore (email: shuai.zhao@ntu.edu.sg).}
\thanks{Corresponding author: Chun Pong Lau.}
}

\hypersetup{pdftitle={Whose Risk Is It? Session-Level Risk Control for Selective Answering When Users Rephrase After a Refusal},
  pdfauthor={Zhongliang Guo, Yan Lin, Yifei Qian, Daizong Liu, Jianfeng Dong, Chun Pong Lau}}
\markboth{arXiv Pre-Print}%
{Guo \MakeLowercase{\textit{et al.}}: Session-Level Risk Control for Selective Answering}

\maketitle
\bstctlcite{IEEEexample:BSTcontrol}

\begin{abstract}
Selective answering lets a question-answering system abstain at low confidence, and conformal risk control certifies that the mass of accepted wrong answers stays below a target level for each query.
Users, however, reword a refused question and submit it again, and they keep the first answer the system shows.
This ordinary behavior breaks the per-query certificate. A refusal selects which intents are asked again, so the risk of the first accepted answer grows with the number of attempts and, with the maximum token probability, reaches two to almost three times the certified level within five attempts on every model and benchmark we tested.
Tightening the per-query certificate restores validity only at a fraction of the first-attempt answers.
We propose \methodlong{} (\method{}), which certifies the first accepted answer of a session.
Retries are decided by a calibrated posterior of correctness under their own threshold, calibrated on the loss of the first accepted answer over a fixed horizon.
We prove that per-query certificates inflate by an explicit law and that the session certificate holds for every stopping time of the user.
With ten open language models on three paraphrase benchmarks, \method{} holds the target risk at every number of attempts on the intent population and under the rewording process it was calibrated on. On human-written rewordings it answers more sessions than memoryless rules on the raw confidence score at the same first-attempt rate.

\end{abstract}


\IEEEpeerreviewmaketitle

\section{Introduction}
\label{sec:intro}

\IEEEPARstart{L}{arge} language models (LLMs) now answer questions in search, customer support and clinical and legal assistants, where a confident wrong answer costs more than a refusal.
Selective answering, which shows an answer only when a confidence score passes a threshold, has become the standard way to trade coverage for reliability~\cite{geifman2017selective,kadavath2022language}.
Conformal risk control and its abstention variants turn this threshold into a certificate: with a few thousand calibration queries, the accepted-wrong mass stays below a chosen level, with a finite-sample bound, for a new query from the same distribution~\cite{angelopoulos2024conformal,abbasiyadkori2024conformal}.

A user who is refused, however, often rewords the question and submits it again, a behavior documented for search engines and for LLM assistants alike~\cite{zhang2018requery,nahar2026unable}, and keeps the first answer the system shows.
What matters to this user, and what a deployment pays for, is the risk of the first accepted answer within the attempts the user makes, not the per-query mass.

\begin{figure}[t]
\centering
\includegraphics[width=\columnwidth]{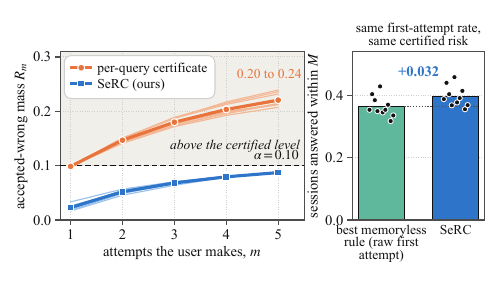}
\caption{A per-query certificate does not survive a rephrase (ParaRel, ten open models, five fitting seeds). Left: accepted-wrong mass of the first accepted answer against attempts, for per-query conformal abstention at $\alpha=0.10$ (orange) and \method{} at its middle first-attempt rate (blue), per model (thin) and mean (bold). Right: \method{} answers more sessions within $M=5$ than the envelope of the memoryless rules on a raw first-attempt score (the bar labeled ``best memoryless rule'') at equal first-attempt rate and certified risk (mean over three rates; dots: models).}
\label{fig:teaser}
\end{figure}

Methods with a risk certificate fall into three groups: per-query certificates for abstention~\cite{angelopoulos2024conformal,abbasiyadkori2024conformal,geifman2017selective}; multi-stage pipelines whose retries belong to the system and are calibrated end to end~\cite{xu2026bcea,badshah2026judge,zhou2026micp,habib2026selectionsafe,wu2026safe}; and stream-level control over distinct queries~\cite{khosravi2026conformal,mohandas2026chance}.
Their certificate covers a query, or a retry policy that the system knows before calibration, and not the first accepted answer of a user who rewords after a refusal.
\Cref{fig:teaser} shows that on ParaRel a per-query certificate at level $0.10$ delivers an accepted-wrong mass of $0.20$ to $0.24$ to a user who makes up to five attempts, on every one of the models we tested.
The reason is an assumption these methods share: the sequence of queries is exogenous to the system's own refusals.
This assumption may not hold when the user rewords after a refusal: the refusal selects which intents are asked again, the attempts at one intent are correlated, and the first accepted answer is a stopped selection whose risk no single-query quantity controls.

An ideal method would therefore meet three requirements:
\begin{enumerate}[label=(\roman*),leftmargin=*,nosep]
\item its certificate must be on the session loss, the first accepted answer within the user's horizon, and must hold uniformly over unknown and adaptive stopping behavior, which existing certificates do not target because the user's policy cannot be folded into the score;
\item its retries must be decided by a calibrated posterior of correctness that combines the signals of the scoring pass, under a threshold of their own, since the sessions that the certificate lets the rule answer depend on how well that statistic ranks the retries. On human-written rewordings a single raw confidence score ranks the retries poorly, and memoryless rules on that score pay for validity in answered sessions (\cref{sec:exp-main});
\item it must be calibrated once, with no model call beyond the scoring pass, at a first-attempt rate fixed in advance.
\end{enumerate}

Instead of certifying each query, we certify the session.
To meet (i), we calibrate on the loss of the first accepted answer over a fixed horizon with fixed-sequence Learn-then-Test, and we show that, because this loss only grows with the horizon, one certificate covers every stopping time of the user.
Each retry is decided by a posterior of correctness learned from the scoring pass, under a single retry threshold, as (ii) requires (\cref{sec:method}).
For (iii), the first-attempt threshold is set on the fitting pool to a rate chosen in advance, and every gain is measured against an envelope of the compared session rules at that rate (\cref{sec:exp-settings,sec:exp-main}).

We make four contributions:
\begin{itemize}[leftmargin=*,nosep]
\item Under user rephrasing, the first accepted answer of a per-query certified rule reaches two to almost three times the certified risk within five attempts with the maximum token probability, and the other confidence scores inflate too, because the refusal selects which intents are asked again.
\item We propose \method{}, a selective-answering rule whose certificate holds for every user stopping time, by calibrating a two-threshold rule on a per-attempt posterior against the first-accepted session loss.
\item We derive the inflation law of per-query certificates, prove the session certificate valid for all stopping times, and describe the session frontier between first-attempt answers and answered sessions.
\item \method{} holds the target risk at every number of attempts on all ten open models and three paraphrase benchmarks we test, on the intent population and under the rewording process it was calibrated on. On human-written rewordings it answers more sessions than memoryless rules on the raw confidence score at the same first-attempt rate on every model, by $1.9$ to $4.4$ percentage points at $\alpha=0.10$.
\end{itemize}

\section{Related Work}
\label{sec:related}

\noindent\textbf{Per-query certificates for abstention.}
Selective prediction at a target risk (SGR) thresholds a confidence score and bounds the selective risk of accepted queries with a binomial tail~\cite{geifman2017selective}.
Conformal risk control (CRC) bounds any bounded monotone loss in finite samples~\cite{angelopoulos2024conformal,abbasiyadkori2024conformal}, and Learn-then-Test casts it as multiple testing over a family of rules~\cite{angelopoulos2025learn,bates2021distribution}.
The reject option trades error against the rejection rate~\cite{chow1970optimum}.
Conformal selection and feedback covariate shift~\cite{jin2023selection,fannjiang2022conformal} control error after a data-dependent selection, and online conformal methods adapt as data arrive~\cite{gibbs2021adaptive,qiao2026counterfactual}.
Selection-conditioned and false discovery rate calibration~\cite{wang2025lec,dong2026cic,lin2026acrcqa,wang2025coin} controls the error among accepted answers of single queries, and group-conditional risk control~\cite{salem2026hgcrc} certifies subpopulations, whereas we certify the first accepted answer of a session for every user stopping time.

\noindent\textbf{Calibrated multi-stage pipelines.}
Recent methods calibrate pipelines that retry on behalf of the system: acquiring more evidence before abstaining~\cite{xu2026bcea}, routing a refused instance to retrieval under a second calibrated threshold~\cite{badshah2026judge}, allocating error budgets across the turns of a reasoning chain~\cite{zhou2026micp}, stopping an agent~\cite{wu2026safe}, and exiting a network early~\cite{habib2026selectionsafe}.
Post-abstention re-attempting with paraphrase ensembles was studied empirically~\cite{varshney2023postabstention}, and sequential methods certify abstention during reasoning~\cite{davidov2026knowing}, stopping in generator-verifier loops~\cite{hegazy2026valid} and prediction sets valid at any stage~\cite{li2026coins}.
In the pipeline methods the system chooses the retries, and the sequential methods are valid over the stages of one run of the system on a fixed input, not over the reworded queries of a user who was refused.

\noindent\textbf{Stream-level and repeated-use control.}
Anytime-valid selective risk over a stream of distinct queries~\cite{khosravi2026conformal,lee2025online} and chance-constrained control of hallucination frequency under repeated generation for a fixed input~\cite{mohandas2026chance} control risks accumulated across independent or system-generated repetitions.
Paraphrase-aware scoring treats user rewording as a one-shot covariate shift for prediction sets and trains a hidden-state proxy of correctness~\cite{xin2026paraphrase}.
Best-of-$N$ resampling of prompt variants defeats safety filters empirically~\cite{hughes2025bestofn}.
None of these works models the selection that rewording until acceptance induces at one latent intent (\cref{thm:inflation}) or certifies the first accepted answer at every stopping time of a refused user who rewords.

\section{Problem Formulation}
\label{sec:formulation}

\begin{figure}[t]
\centering
\includegraphics[width=\linewidth]{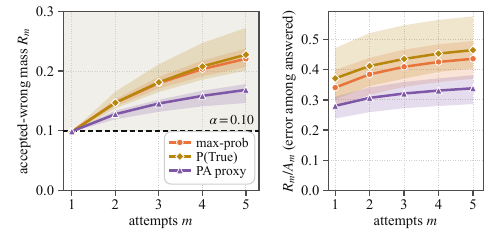}
\caption{Per-query certificates under user rephrasing on ParaRel (full paraphrase pools). Left: accepted-wrong mass $R_m$ of the first accepted answer against the number of attempts $m$, for per-query conformal abstention at $\alpha=0.10$ (dashed line) with three confidence scores, ten open models (mean and range; nine for P(True), whose Mistral-7B cell is degenerate). Right: error rate among the answered sessions, $R_m/A_m$.}
\label{fig:revisiting}
\end{figure}

\noindent\textbf{Selective answering with a per-query certificate.}
A question-answering system receives a query $x$, produces an answer $A(x)$ and a confidence score $\score(x)\in\mathbb{R}$, and a selective rule decides whether to show the answer ($\accept=1$) or to abstain ($\accept=0$).
Correctness is $\corr(x)\in\{0,1\}$.
A per-query certificate at level $\level$ is a statement of the form
\begin{equation}
\label{eq:perquery}
\Prob\big(\accept(x)=1,\ \corr(x)=0\big)\le\level
\end{equation}
for one query drawn from the deployment distribution, obtained by conformal risk control or by the Learn-then-Test procedure on the loss $\ind{\accept=1,\corr=0}$~\cite{angelopoulos2024conformal,angelopoulos2025learn}.
We call the left-hand side of \cref{eq:perquery} the accepted-wrong mass.
It is a joint probability and not the error rate among the answered queries, which \cref{fig:revisiting} (right) and \cref{sec:exp-main} report for sessions and which is not part of the certificate.

\noindent\textbf{Sessions.}
A user has an intent $\intent$.
The user submits a paraphrase $x_1$ of the intent and, whenever the system abstains, may reword it and submit $x_2,x_3,\dots$ until an answer is shown or the user gives up.
Attempt $j$ produces $(\score_j,\corr_j,A_j)$ and the rule's decision $\accept_j$, and for a horizon $m$ the session loss is the loss of the first accepted answer,
\begin{equation}
\label{eq:sessionloss}
\Lm{m}=\sum_{j=1}^{m}\ind{\accept_1=\dots=\accept_{j-1}=0,\ \accept_j=1,\ \corr_j=0},
\end{equation}
and we write $\Rm{m}=\E[\Lm{m}]$ for the session risk of an $m$-persistent user, $\Am{m}=\Prob(\text{some attempt }j\le m\text{ is accepted})$ for the answered-within-$m$ mass, and $\Fr=\Prob(\accept_1=1)$ for the first-attempt answer rate.

\begin{definition}[Session validity]
\label{def:validity}
A rule is session-valid at level $\level$ over horizon $\horizon$ if $\sup_{\stoptime}\E[\Lm{\stoptime}]\le\level$, where the supremum is over all stopping times $\stoptime\le\horizon$ of the user, adapted to what the user has observed.
\end{definition}

\begin{assumption}[Latent intent]
\label{as:latent}
Intents $\intent_i$ are i.i.d.\ from a distribution $\intentlaw$. Given $\intent$, the attempts $(\score_j,\corr_j)$ of a session are i.i.d.\ from $P_\intent$.
On real paraphrase pools a session is a uniformly random order of a finite pool of $K$ paraphrases with fixed per-paraphrase outcomes, and we state separately which results need the i.i.d.\ form.
\end{assumption}
\begin{assumption}[First accepted answer]
\label{as:first}
The session ends at the first accepted attempt, and the loss is that of the accepted answer.
\end{assumption}
\begin{assumption}[Calibration sessions]
\label{as:calib}
Calibration sessions are complete potential sessions of $\horizon$ attempts of intents drawn i.i.d.\ from $\intentlaw$, the deployment intent law, and independent of the deployment sessions: every attempt is scored and labeled whether or not a rule would have shown it, from the same answering model, decoding, probes and labeling as deployment.
Their paraphrase sequences follow the rewording process of deployment.
The paraphrase sequence does not depend on the rule, because a refusal is the same plain message under every rule, and every learned component is fit on data independent of the calibration sessions.
\end{assumption}
\begin{assumption}[Session linkage and cap]
\label{as:cap}
The system observes the attempt index $j$ and the refused history of the same intent, and refuses every attempt $j>\horizon$ (or the certificate is stated for $m\le\horizon$ only).
\end{assumption}

\cref{as:calib} asks the calibration sessions to be collected under the rewording process of deployment, so users whose rewordings depend on information correlated with correctness, such as partial knowledge of the answer, are covered only when the calibration sessions come from the same users.
Under \cref{as:latent}, for a single-threshold rule, which accepts attempt $j$ iff $\score_j\ge\lambda$, we write $\acc(\intent)=P_\intent(\score\ge\lambda)$ for the acceptance probability, $\wrong(\intent)=P_\intent(\score\ge\lambda,\corr=0)$ for the accepted-wrong probability, and $\cerr(\intent)=\wrong(\intent)/\acc(\intent)$ (zero when $\acc=0$) for the conditional error.
In the finite-pool form, $P_\intent$, the law of each single attempt, is the uniform law on the pool of $\intent$, so that $\acc=k_{\acc}/K$, $\wrong=k_{\wrong}/K$ and $\cerr=k_{\wrong}/k_{\acc}$ for an intent with $k_{\acc}$ accepted and $k_{\wrong}$ accepted-wrong paraphrases.

\section{Revisiting Per-Query Certificates under User Rephrasing}
\label{sec:revisiting}

\noindent\textbf{Settings.}
We use the ParaRel benchmark of human-written paraphrase templates for relational facts~\cite{elazar2021measuring} (7{,}059 facts of 13 relations with a single gold answer) and ten open instruction-tuned models from five families.
We compare three confidence scores: the maximum token probability, the model's own true-or-false judgment (P(True))~\cite{kadavath2022language} and the hidden-state proxy of paraphrase-aware scoring (PA proxy)~\cite{xin2026paraphrase}, and the trend analysis below adds the sequence log-probability and the sample-agreement count.
For each model and score, a per-query conformal abstention rule is calibrated at $\level=0.10$ on $\ncal=2{,}400$ single attempts, and a session presents one fact's paraphrases in a uniformly random order.
We report $\Rm{m}$, $m\le5$, averaged over $400$ calibration/test splits (\cref{sec:exp-settings}).

\subsection{The Limitation of Per-Query Certificates}
\label{sec:rev-inflation}

\Cref{fig:revisiting} shows that the certificate holds at the first attempt ($\Rm{1}$ between $0.093$ and $0.100$ at $\level=0.10$) and is exceeded from the second attempt on in every non-degenerate (model, score) cell of the three scores.
The risk $\Rm{5}$ reaches $0.20$ to $0.24$ with the maximum token probability and $0.146$ to $0.273$ across the three scores, and the error rate among answered sessions also rises (right panel).
Since the PA proxy inflates as well, a weak score is not the cause.

\begin{theorem}[Inflation identity]
\label{thm:inflation}
Let a single-threshold rule accept every attempt $j$ iff $\score_j\ge\lambda$, with no cap.
Under \cref{as:first} and the i.i.d.\ form of \cref{as:latent}, for every $m\ge1$,
\begin{equation}
\label{eq:inflation}
\begin{aligned}
\Rm{m}&=\E_{\intentlaw}\big[\cerr(\intent)\,\big(1-(1-\acc(\intent))^{m}\big)\big],\\
\Rm{m}-\Rm{1}&=\E_{\intentlaw}\big[\cerr(\intent)\,\big((1-(1-\acc(\intent))^{m})-\acc(\intent)\big)\big]\ge0 .
\end{aligned}
\end{equation}
\end{theorem}

\begin{proof}
Fix $\intent$ and drop it from the notation.
Given $\intent$ the attempts are i.i.d., so the first acceptance occurs at attempt $j$ with probability $(1-\acc)^{j-1}\acc$, and the accepted answer is then wrong with probability $\cerr=\wrong/\acc$.
If $\acc=0$, no attempt is accepted and the loss is zero.
By \cref{as:first}, $\Lm{m}$ is the loss of the first accepted answer, so
\begin{equation}
\label{eq:proof-Lm}
\E[\Lm{m}\mid\intent]=\sum_{j=1}^{m}(1-\acc)^{j-1}\acc\,\cerr=\cerr\,\big(1-(1-\acc)^{m}\big).
\end{equation}
Averaging over $\intent\sim\intentlaw$ gives the first line of \cref{eq:inflation}.
Subtracting the case $m=1$ leaves $\cerr\,\acc\sum_{j=2}^{m}(1-\acc)^{j-1}\ge0$, which gives the second line.
\end{proof}

\begin{corollary}
\label{cor:inflation}
Under the conditions of \cref{thm:inflation}, $\Rm{m}$ is non-decreasing in $m$ and converges to $\E_{\intentlaw}[\cerr(\intent)]$.
For $m\ge2$, $\Rm{m}=\Rm{1}$ iff $\wrong(\intent)=0$ or $\acc(\intent)=1$ for $\intentlaw$-almost every $\intent$.
In particular, $\Rm{m}\le\level$ for every $m$ iff $\E_{\intentlaw}[\cerr(\intent)]\le\level$.
\end{corollary}

\begin{proof}
The summands in \cref{eq:proof-Lm} are non-negative, so $\Rm{m}$ is non-decreasing, and by monotone convergence $\Rm{m}\to\E_{\intentlaw}[\cerr\,\ind{\acc>0}]=\E_{\intentlaw}[\cerr]$, since $\cerr=0$ on $\{\acc=0\}$.
For $m\ge2$ the increment $\cerr\,\acc\sum_{j=2}^{m}(1-\acc)^{j-1}$ vanishes iff $\cerr\acc=\wrong=0$ or $\acc=1$, and it is non-negative, so $\Rm{m}=\Rm{1}$ iff this holds almost surely.
Finally, $\sup_m\Rm{m}=\lim_m\Rm{m}=\E_{\intentlaw}[\cerr]$.
\end{proof}

The limit $\E_{\intentlaw}[\cerr]$ is the intent-averaged conditional error, whereas a per-query certificate controls only $\Rm{1}=\E_{\intentlaw}[\wrong]$.

\cref{sec:exp-theory} checks the finite-pool counterpart of \cref{eq:inflation} on pools of ten paraphrases.

\begin{table}[t]
\centering
\caption{The price of per-query fixes (ParaRel, $\alpha=0.10$, $M=5$, mean over ten models and five fitting seeds): realized session risk, first-attempt rate and answered sessions of four memoryless rules against \method{} at $w=0.5$, which answers the most sessions among rows within $\alpha$. $^{\times}$: above $\alpha$ on some model.}
\label{tab:price}
{\footnotesize\setlength{\tabcolsep}{3pt}\begin{tabular}{lccc}
\toprule
rule & $\max_{m\le M} R_m$ & $F$ & $A_M$ \\
\midrule
Per-query conformal abst. & 0.220$^{\times}$ & 0.293 & 0.508 \\
Bonferroni rule ($\alpha/M$) & 0.052 & 0.103 & 0.198 \\
Sticky refusal & 0.088 & 0.273 & 0.273 \\
Fixed threshold (all attempts) & 0.087 & 0.153 & 0.282 \\
\method{} (ours) & 0.087 & 0.198 & \textbf{0.397} \\
\bottomrule
\end{tabular}

\nocite{
  yam2025myface,
  guo2026artwork,
  guo2024laaca,
  liu2026diffprotect,
  lin2026priorasskill,
  qian2026tdcount,
  wang2026harmreduction,
  zhao2026exploring,
  liu2026agentsurvey,
  liu2026phase,
  zhao2026metacognitive,
  yang2026pointcloud,
  zhou2026posecompass,
  li2026fedkd,
  zhao2026p2p,
  ai2026hardlabel,
  duan2026gaitprotector,
  lei2026gazesync,
  li2026safetwinnet,
  li2026w2sdefense,
  liu2026graybox,
  guo2025thesis,
  hu2025syntactic,
  li2025guardfed,
  guo2025beyond,
  li2025fairseg,
  zhao2025roptester,
  lei2025transferable,
  li2025flsurvey,
  qian2025perspective,
  qian2025t2icount,
  lei2025instant,
  zhao2025backdoorsurvey,
  guo2026affect,
  zhao2024weaktostrong,
  guo2024signature,
  qian2024semisupervised,
  guo2023siamese,
  guo2026protective,
  lin2026agentic,
  guo2026solo,
  zhao2024breaking,
  wang2025hripbench,
  guo2025pca}}
\end{table}

\subsection{What Governs the Inflation}
\label{sec:rev-cause}

\cref{thm:inflation,cor:inflation} attribute the inflation to intents that are accepted with probability strictly between zero and one and are sometimes accepted wrongly, which suggests that it shrinks when acceptance is strongly correlated within an intent.
Measuring the within-intent correlation of acceptance, $\rhoacc$, on every non-degenerate (model, score) cell of the five scores, the inflation $\Rm{5}-\Rm{1}$ decreases with $\rhoacc$ (Spearman $-0.68$ over $43$ cells, clustered permutation $p<0.001$), a descriptive association.
Within one score across models, the maximum token probability, P(True) and the sequence log-probability agree ($-0.75$, $-0.77$ and $-0.72$, $p\le0.012$), the PA proxy is not significant ($-0.28$, $p=0.214$), and the sample-agreement count, non-degenerate on $4$ models, has the opposite sign ($0.80$).
On the same pools of ten paraphrases, the per-cell plug-in of \cref{eq:inflation} lies within $0.03$ of the measured inflation on $95$ percent of the cells.

\begin{figure*}[t]
\centering
\includegraphics[width=\linewidth]{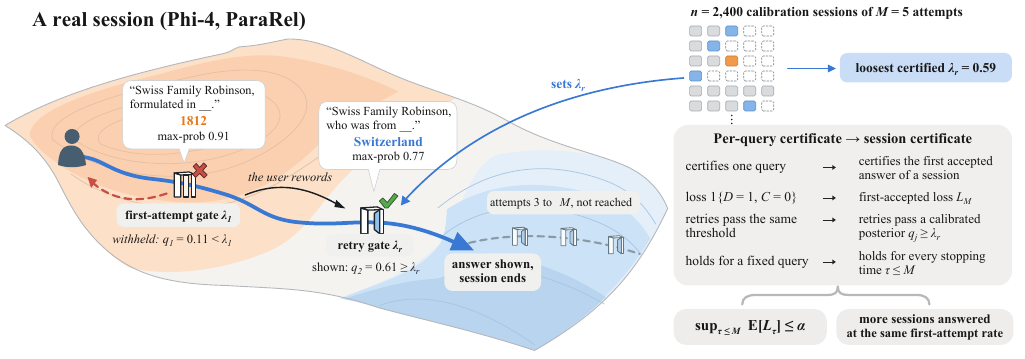}
\caption{Overview of \method{} on a real session (Phi-4, ParaRel, calibration split 0). Left: the posterior $\post_j$ of each attempt comes from a logistic model on the scoring-pass features, and attempt $1$ is shown iff $\post_1\ge\lamone$, where $\lamone$ fixes the first-attempt rate in advance, and a reworded retry iff $\post_j\ge\lamrest$, until the first shown answer or $M$ attempts. Here the wrong first answer (high max-prob) is withheld by its low posterior and the reworded attempt is answered correctly. Top right: the $n$ complete calibration sessions (grey: refused; blue: accepted and correct; orange: accepted and wrong; dashed: attempts after the first acceptance, which $L_M$ does not use) and the loosest $\lamrest$ certified by a fixed-sequence test of $R_M\le\alpha$. Bottom right: what the session certificate changes with respect to a per-query certificate; the last line refers to human-written rewordings and to memoryless rules on the raw score.}
\label{fig:pipeline}
\end{figure*}

\subsection{The Price of Per-Query Fixes}
\label{sec:rev-price}

Per-query levels can restore session validity under the cap of \cref{as:cap} (\cref{prop:perquery}).
Without it they cannot in the i.i.d.\ form, and on finite pools only at the level $\level/K$ (\cref{prop:uncapped}).

\begin{proposition}[Capped per-query levels]
\label{prop:perquery}
Under \cref{as:first,as:cap} and the i.i.d.\ form of \cref{as:latent}, if a single-threshold rule has $\Rm{1}\le1-(1-\level)^{1/\horizon}$, the \v{S}id\'ak level~\cite{sidak1967rectangular}, then $\Rm{m}\le\level$ for every $m\le\horizon$, and no larger per-query level has this property for every intent law.
Under \cref{as:first,as:cap}, the same holds with the Bonferroni level $\level/\horizon$ in place of the \v{S}id\'ak level when sessions follow the finite-pool form of \cref{as:latent}, or more generally when every position $j\le\horizon$ has the attempt-$1$ marginal law, and no larger level suffices for every finite-pool intent law.
\end{proposition}

\begin{proof}
Since $\Lm{m}\le\Lm{\horizon}$ pathwise for $m\le\horizon$, it suffices to bound $\Rm{\horizon}$.
Let $\level'=\Rm{1}=\E_{\intentlaw}[\wrong]$.
The cap does not change $\Rm{m}$ for $m\le\horizon$, so \cref{thm:inflation} gives $\Rm{\horizon}=\E_{\intentlaw}[\cerr\,(1-(1-\acc)^{\horizon})]=\E_{\intentlaw}[\wrong\,g(\acc)]$ where $g(\acc)=(1-(1-\acc)^{\horizon})/\acc$ is decreasing on $(0,1]$ and intents with $\acc=0$ contribute zero.
Since $\wrong\le\acc$ and $g$ is decreasing, $\wrong\,g(\acc)\le\wrong\,g(\wrong)=1-(1-\wrong)^{\horizon}$ when $\wrong>0$, and both terms vanish when $\wrong=0$.
The right-hand side is concave in $\wrong$, and Jensen's inequality gives
\[
\Rm{\horizon}=\E_{\intentlaw}[\wrong\,g(\acc)]\le\E_{\intentlaw}\big[1-(1-\wrong)^{\horizon}\big]\le1-(1-\level')^{\horizon}.
\]
Equality holds for the law that puts every intent at $\acc=\wrong=\level'$, so $\Rm{\horizon}\le\level$ for every intent law iff $\level'\le1-(1-\level)^{1/\horizon}$.

For the Bonferroni level, $\Lm{\horizon}\le\sum_{j\le\horizon}\ind{\accept_j=1,\corr_j=0}$.
Under a uniformly random order of a finite pool every position has the attempt-$1$ marginal law, as it does by hypothesis in the second case, so each summand has mean $\Rm{1}$ and $\Rm{\horizon}\le\horizon\level'$.
The bound is tight.
Let a fraction $\eta$ of the intents have a pool of $K\ge\horizon$ paraphrases of which exactly one is accepted and its answer is wrong, and let no paraphrase of the other intents be accepted.
Under a uniformly random order $\Rm{1}=\eta/K$ and $\Rm{\horizon}=\eta\horizon/K$, so $\Rm{\horizon}>\level$ as soon as $\Rm{1}>\level/\horizon$.
\end{proof}

\begin{proposition}[Uncapped per-query levels]
\label{prop:uncapped}
Under \cref{as:first} and the i.i.d.\ form of \cref{as:latent}, for single-threshold rules without a cap, no per-query level $\level'>0$ implies $\sup_m\Rm{m}\le\level$ for every intent law, and the single-attempt law of $(\accept,\corr)$ does not determine $\lim_m\Rm{m}$.
Single-attempt data bound $\E_{\intentlaw}[\cerr]$ by $1-\E_{\intentlaw}[\acc]+\E_{\intentlaw}[\wrong]$, with equality when every intent has $\acc=1$ or $\cerr=1$.
Under the finite-pool form of \cref{as:latent} instead, with a common pool size $K$, $\sup_m\Rm{m}=\E_{\intentlaw}[\cerr]\le K\,\E_{\intentlaw}[\wrong]$, so the per-query level $\level/K$ implies $\sup_m\Rm{m}\le\level$.
\end{proposition}

\begin{proof}
For the first claim, let every intent have $\acc=\wrong=\level'$.
Then $\Rm{1}=\level'$ and $\Rm{m}=1-(1-\level')^{m}\to1$.
For the second, two laws suffice.
Law A gives every intent $\acc=\nicefrac12$ and $\wrong=\nicefrac14$, Law B gives half of the intents $\acc=1$ and $\wrong=\nicefrac12$ and the other half $\acc=0$, and in both laws every refused attempt is wrong.
Both give the single-attempt law $\Prob(\accept=1,\corr=0)=\Prob(\accept=1,\corr=1)=\nicefrac14$ and $\Prob(\accept=0,\corr=0)=\nicefrac12$, but $\Rm{m}\to\nicefrac12$ under A by \cref{eq:inflation}, and $\Rm{m}=\nicefrac14$ for every $m$ under B.
For the bounds, since $1-\acc+\wrong-\cerr=(1-\acc)(1-\cerr)\ge0$, we get $\E_{\intentlaw}[\cerr]\le1-\E_{\intentlaw}[\acc]+\E_{\intentlaw}[\wrong]$, with equality when every intent has $\acc=1$ or $\cerr=1$.
In a uniformly random order of a finite pool of size $K$, $\Rm{m}=\Rm{K}$ for $m\ge K$ and $\Rm{K}=\E_{\intentlaw}[k_{\wrong}/k_{\acc}]=\E_{\intentlaw}[\cerr]$, since the first accepted paraphrase is uniform among the $k_{\acc}$ accepted ones, and $\Rm{m}\le\Rm{K}$ for $m<K$ since $\Lm{m}\le\Lm{K}$ pathwise, so $\sup_m\Rm{m}=\E_{\intentlaw}[\cerr]$.
An intent with $k_{\acc}$ accepted and $k_{\wrong}$ accepted-wrong paraphrases has $\cerr=k_{\wrong}/k_{\acc}\le k_{\wrong}=K\wrong$, so $\E_{\intentlaw}[\cerr]\le K\,\E_{\intentlaw}[\wrong]$, and $\Rm{1}\le\level/K$ gives $\sup_m\Rm{m}\le\level$.
\end{proof}

Memoryless rules, which threshold the score of each attempt with one threshold for attempt $1$ and one for the retries (\cref{sec:theory-frontier}), can restore validity on the raw confidence score: for instance sticky refusal, which refuses every retry, and the Bonferroni rule of \cref{prop:perquery}, a per-query certificate at $\level/\horizon$ deployed at every attempt.
\cref{tab:price} shows that both hold $\Rm{m}\le\level$ for $m\le\horizon$, but the Bonferroni rule answers $0.10$ of first attempts on average against $0.29$ for the per-query rule, and sticky refusal answers no retry.

\section{Methodology}
\label{sec:method}

\noindent\textbf{Design idea.}
The user's retry policy is unknown, but the loss of the first accepted answer can only grow with the horizon, $\Lm{\stoptime}\le\Lm{\horizon}$, so one certificate on $\Lm{\horizon}$ over complete calibration sessions covers every stopping time of the user.
What remains is the statistic that decides the retries, since the certificate costs answered sessions when that statistic ranks the retries poorly.

\begin{definition}[Session-level selective answering]
\label{def:good}
Given $\level$, $\horizon$ and a first-attempt rate $\Fr_0$, the design problem is to maximize $\Am{\horizon}(r)$ over rules $r$ that are session-valid at level $\level$ over $\horizon$ (\cref{def:validity}) and have $\Fr(r)=\Fr_0$.
We call $\Am{\horizon}$ at a matched first-attempt rate the responsiveness of $r$.
\end{definition}

\noindent\textbf{Step 1: a calibrated per-attempt posterior.}
At attempt $j$, \method{} computes from the scoring pass of \cref{fig:pipeline} the features $c_j$ of the current attempt.
They are the log-odds of the maximum token probability of the answer, the log-odds of the model's own true-or-false judgment of its answer~\cite{kadavath2022language}, and the correctness probability of a small probe on the last-layer hidden state~\cite{azaria2023internal,kossen2024semantic}, adapted from the proxy model of paraphrase-aware scoring~\cite{xin2026paraphrase}.
Used alone as a confidence score, this probe is the PA proxy of \cref{sec:revisiting}.
To these it adds the log-odds of the agreement among five sampled answers (sample consistency), a low-dimensional embedding of the question template and the attempt index.
On ParaRel and PopQA the main configuration uses a one-hot code of the relation (NQ-open has one), which a deployment does not observe and the relation-free variant of \cref{sec:exp-main} drops.
A logistic model maps $c_j$ to a posterior $\post_j=\hat\Prob(\corr_j=1\mid c_j)$.
It is fit on a pool of sessions disjoint from the calibration data, for attempt $j\ge2$ on the attempts a fixed-threshold rule would still reach.

\begin{algorithm}[t]
\caption{\method{}: calibration and deployment}
\label{alg:serc}
\small
\begin{algorithmic}[1]
\STATE \textbf{Input:} fitting pool $\mathcal{D}_{\mathrm{fit}}$, calibration sessions $\{(\score_{ij},\corr_{ij},c_{ij})_{j\le\horizon}\}_{i\le\ncal}$, level $\level$, confidence $\conf$, target first-attempt position $w$
\STATE Fit the posterior $\post(\cdot)$ on $\mathcal{D}_{\mathrm{fit}}$; set $\lamone$ to the $(1-r(w))$-quantile of $\post_1$ on $\mathcal{D}_{\mathrm{fit}}$; build the grid $+\infty=\lamrest^{(0)}>\lamrest^{(1)}>\dots>\lamrest^{(G)}$ from the quantiles of $\post$ on $\mathcal{D}_{\mathrm{fit}}$
\FOR{$g=0,\dots,G$}
\STATE Compute $\Lm{\horizon}^{(i)}$ for every calibration session under $(\lamone,\lamrest^{(g)})$ and the Hoeffding--Bentkus p-value $p_g$ of $H_g:\Rm{\horizon}>\level$
\STATE \textbf{if} $p_g>\conf$ \textbf{then break}
\ENDFOR
\STATE \textbf{if} $g=0$ was not certified \textbf{then} run the fixed sequence of sticky rules on the raw score
\STATE \textbf{if} the fallback was entered \textbf{then} deploy the loosest certified sticky rule on the raw score (attempt $1$ only; the all-refusing rule if none is certified)
\STATE \textbf{else Deploy:} show attempt $1$ iff $\post_1\ge\lamone$; show attempt $j\ge2$ iff $\post_j\ge\lamrest^{(g^{*})}$ with the loosest certified $g^{*}$; refuse attempts $j>\horizon$
\end{algorithmic}
\end{algorithm}

\noindent\textbf{Step 2: two thresholds at a matched first-attempt rate.}
\method{} shows attempt $1$ iff $\post_1\ge\lamone$ and attempt $j\ge2$ iff $\post_j\ge\lamrest$, and refuses every attempt beyond $\horizon$.
The first-attempt threshold $\lamone$ is the quantile of $\post_1$ on the fitting pool at a target first-attempt rate $r(w)=f_{\mathrm{fix}}+w\,(f_{\mathrm{st}}-f_{\mathrm{fix}})$, where $f_{\mathrm{fix}}$ and $f_{\mathrm{st}}$ are the first-attempt rates of the fixed-threshold and sticky rules on the raw score certified on the fitting pool and $w\in\{0.25,0.5,0.75\}$.
The compared rules with a raw first-attempt score and a first-attempt target use the same quantile of the raw score.
At $w=0.5$ the resulting rate is $0.20$, against $0.29$ for the per-query rule, which is not session-valid, and $0.27$ for certified sticky refusal (\cref{tab:price}).

\noindent\textbf{Step 3: certify the session with one fixed-sequence test.}
For calibration, \method{} uses $\ncal$ complete sessions of $\horizon$ attempts each (\cref{as:calib}) and the first-accepted loss $\Lm{\horizon}$ of \cref{eq:sessionloss}.
For the $\lamone$ of Step 2 (each first-attempt rate is a separate run with its own certificate) it tests sticky refusal at $\lamone$ and then the values of $\lamrest$ along a grid built on the fitting pool, from strict to loose, with the Hoeffding--Bentkus p-value of $H_{\lamrest}:\Rm{\horizon}>\level$ at confidence $1-\conf$.
It certifies every value before the first non-rejection (fixed-sequence Learn-then-Test~\cite{angelopoulos2025learn}) and deploys the loosest one.
Only if sticky refusal at $\lamone$ is not certified does it enter a second fixed sequence over sticky rules on the raw score, from strict to loose, certified on the same calibration sessions.
By \cref{thm:validity}, the deployed rule is certified for every stopping time at confidence $1-\conf$ when the fallback thresholds the same statistic and at $1-2\conf$ with the raw-score fallback of \cref{alg:serc}.

\noindent\textbf{Complexity and defaults.}
Calibration (\cref{alg:serc}) costs one pass over the $\ncal\horizon$ scored attempts per grid point, $O(\ncal\horizon G)$.
The defaults, all fixed before the main experiments were run (\cref{sec:exp-settings}), are $\horizon=5$, $\level=0.10$, $\conf=0.1$, $\ncal=2{,}400$ sessions, $G=201$ grid points and logistic regression with unit $\ell_2$ penalty.

\noindent\textbf{Relation to multi-stage calibration.}
Judge, retrieve or abstain~\cite{badshah2026judge} also uses two thresholds, but its second stage is a retrieval call that the system makes, and path-maximum constructions for early exit~\cite{habib2026selectionsafe} certify stopping stages that the system chooses.
\method{} certifies the first accepted answer under stopping times that the user chooses.

\section{Theoretical Analysis}
\label{sec:theory}

This section proves the session certificate and then defines the trade-off between first-attempt answers and answered sessions.

\subsection{Validity for Every Stopping Time}
\label{sec:theory-validity}

The procedure of \cref{sec:method} (\cref{alg:serc}) fixes $\lamone$ and a grid of retry thresholds on the fitting pool.
Its main sequence tests $H_0$, the hypothesis $\Rm{\horizon}>\level$ for sticky refusal at $\lamone$, and then the hypotheses of $(\lamone,\lamrest)$ along the grid from strict to loose, rejecting while $p\le\conf$ and stopping at the first non-rejection.
If $H_0$ is not rejected, a fallback sequence tests sticky rules from strict to loose in the same way.
Call a rule $r$ feasible if $\Rm{\horizon}(r)\le\level$.

\begin{theorem}[Validity for every stopping time]
\label{thm:validity}
Under \cref{as:first,as:calib,as:cap}, let $\lamone$, the per-attempt statistics and the retry grid of the main sequence be fixed independently of the $\ncal$ calibration sessions, let the fallback grid be arbitrary, and let $\{r_k\}$ be the rules certified by the procedure above with Hoeffding--Bentkus p-values.
If the fallback thresholds the same attempt-$1$ statistic as $H_0$, then with probability at least $1-\conf$ over the calibration sessions every certified rule satisfies
\begin{equation}
\label{eq:validity}
\sup_{\stoptime\le\horizon}\E\big[\Lm{\stoptime}(r_k)\bigm|\text{calibration sessions}\big]\le\level,
\end{equation}
where the supremum is over all stopping times $\stoptime\le\horizon$, whatever information they are adapted to, and under the cap of \cref{as:cap} a user with any stopping time $\stoptime$, bounded or not, incurs $\Lm{\stoptime\wedge\horizon}$ and is covered by the same bound.
In particular $r_k$ is session-valid at level $\level$ over $\horizon$ (\cref{def:validity}) and $\Rm{m}(r_k)\le\level$ for every $m\le\horizon$.
If the fallback thresholds a different attempt-$1$ statistic fixed independently of the calibration sessions, such as the raw score in \cref{alg:serc}, the same holds with probability at least $1-2\conf$.
\end{theorem}

\begin{proof}
\emph{Step 1: the certified set has family-wise error at most $\conf$.}
By \cref{as:calib}, for every rule $r$ fixed independently of the calibration sessions, the losses $\Lm{\horizon}^{(i)}(r)$, $i\le\ncal$, are i.i.d.\ Bernoulli with mean $\Rm{\horizon}(r)$, the deployment risk under \cref{as:cap}.
The p-value $p(r)$ of $H_r:\Rm{\horizon}(r)>\level$ is a non-decreasing function of the loss count $\sum_i\Lm{\horizon}^{(i)}(r)$ and satisfies $\Prob(p(r)\le\conf)\le\conf$ under $H_r$~\cite{bates2021distribution,angelopoulos2025learn}.

Let $s(\lambda)$ be the sticky rule that accepts attempt $1$ iff its statistic is at least $\lambda$ and refuses every later attempt, so that $H_0$ is the hypothesis of $s(\lamone)$.
Its session loss $\ind{\text{statistic of attempt }1\ge\lambda,\ \corr_1=0}$ is non-increasing in $\lambda$ on every session, hence so are its loss count, its p-value and $\Rm{\horizon}(s(\lambda))$.
Let $\lambda^{*}$ be the strictest infeasible sticky threshold and $E^{*}=\{p(s(\lambda^{*}))\le\conf\}$ ($E^{*}=\emptyset$ if every sticky rule is feasible).
Since $\lambda^{*}$ does not depend on the calibration data, $\Prob(E^{*})\le\conf$.
If the infeasible thresholds have no strictest element, $E^{*}$ is the increasing union of the corresponding events along infeasible thresholds increasing to their supremum, and $\Prob(E^{*})\le\conf$ by continuity of the measure.
By monotonicity, rejecting any infeasible sticky rule implies $E^{*}$, for any grid and any order of testing.

\emph{Case 1: $s(\lamone)$ is infeasible.}
Rejecting $H_0$ implies $E^{*}$.
Every later rejection in the main sequence requires the rejection of $H_0$, and every false rejection in the fallback rejects an infeasible sticky rule, so both imply $E^{*}$.

\emph{Case 2: $s(\lamone)$ is feasible.}
The fallback is entered only if $p(s(\lamone))>\conf$.
A sticky rule stricter than $\lamone$ is feasible, and a looser one has a p-value of at least $p(s(\lamone))$ and is not rejected, so the fallback rejects no infeasible rule.
In the main sequence, whose order is fixed by the fitting pool, a false rejection requires the rejection of the first true null, which has probability at most $\conf$~\cite{angelopoulos2025learn}.
This uses only the order and no monotonicity of the loss in $\lamrest$, which fails pathwise, since loosening $\lamrest$ can let a correct answer at attempt $2$ precede a wrong one at attempt $3$.

In both cases the family-wise error is at most $\conf$.
Cases 1 and 2 hold for any set of sticky thresholds, so the fallback grid may be built on the calibration sessions.

\emph{Step 2: pathwise dominance.}
By \cref{eq:sessionloss}, $\Lm{m}$ is a sum of non-negative indicators over $j\le m$, so $\Lm{\stoptime}\le\Lm{\horizon}$ pointwise for every $\stoptime\le\horizon$.
On the event of Step 1, for every certified $r_k$, $\E[\Lm{\stoptime}(r_k)\mid\text{calibration data}]\le\Rm{\horizon}(r_k)\le\level$, and $\stoptime\equiv m$ gives the claim for fixed $m$.
Under the cap of \cref{as:cap}, a user with any stopping time $\stoptime$ incurs $\Lm{\stoptime\wedge\horizon}$, which gives the clause on unbounded stopping times.

\emph{Step 3: the raw-score fallback.}
If the fallback thresholds a different statistic, such as the raw score in \cref{alg:serc} while $H_0$ thresholds $\post_1$, the two sticky families are not nested and Case 2 does not apply to the fallback.
The main sequence alone has family-wise error at most $\conf$, since its order is fixed by the fitting pool and a false rejection requires the rejection of its first true null.
The sticky rules on that statistic form a second family whose loss is non-increasing in the threshold on every session, so the argument before Case 1, applied to this family, bounds the probability that the fallback rejects an infeasible rule by $\conf$ for any grid and order.
The union bound over these two events gives $1-2\conf$.
\end{proof}

\begin{remark}[Raw-score fallback]
\label{rem:fallback}
When \cref{alg:serc} does not enter the fallback, its output coincides with that of the procedure that stops after the main sequence and deploys the all-refusing rule if $H_0$ is not rejected, and that procedure has family-wise error at most $\conf$.
On the main ParaRel experiments at $\level=0.10$ the fallback is not entered on any split (\cref{sec:exp-settings}), so their certified rules are outputs of this level-$\conf$ procedure.
\end{remark}

\subsection{The Session Frontier}
\label{sec:theory-frontier}

The operating point of a rule $r$ is $(\Fr(r),\Am{\horizon}(r))$.
The memoryless family consists of the rules that accept attempt $1$ iff $\score_1\ge\lamone$ and attempt $j\ge2$ iff $\score_j\ge\lamrest$, on the raw score or on a per-attempt posterior in its place, so that they use the session state only through the attempt index.
Sticky refusal is the member with $\lamrest=+\infty$ and the single-threshold rule the member with $\lamrest=\lamone$.

\begin{definition}[Session frontier]
\label{def:frontier}
The session frontier of a family of rules is the upper concave envelope of the operating points of its feasible rules.
\end{definition}

\begin{remark}[Mixtures]
\label{rem:mixtures}
Under \cref{as:first,as:cap}, let $r_\pi$ draw, once per session, the feasible rule $r_1$ with probability $\pi$ and the feasible rule $r_2$ otherwise.
Session-level expectations are linear in the coin, so $\Rm{\horizon}(r_\pi)\le\level$ and the operating point of $r_\pi$ is the corresponding convex combination.
A point of the frontier lies on a segment between feasible points or is a limit of such points, so it is attained or approached by a feasible mixture.
The operating points of all per-session mixtures with $\Rm{\horizon}\le\level$, including mixtures of an infeasible rule with a slack one, can lie above the frontier, and we call the upper boundary of this set the linear-programming (LP) frontier.
\end{remark}

\begin{proposition}[Maximal-$\Fr$ end of the memoryless frontier]
\label{prop:maxF}
Under \cref{as:first,as:cap}, let the law of $\score_1$ have no atoms and $\Prob(\corr_1=0)>\level$, and let $\lamone^{*}$ be the loosest $\lamone$ with $\Rm{1}(\lamone)\le\level$.
The maximal-$\Fr$ end of the frontier of the memoryless family is sticky refusal at $\lamone^{*}$ iff $\Rm{\horizon}(\lamone^{*},\lamrest)>\level$ for every $\lamrest$ with $\Am{\horizon}(\lamone^{*},\lamrest)>\Fr(\lamone^{*})$.
\end{proposition}

\begin{proof}
Without atoms, $\lamone\mapsto\Rm{1}(\lamone)$ is continuous and non-increasing, from $\Prob(\corr_1=0)>\level$ at $-\infty$ to $0$ at $+\infty$, so $\lamone^{*}$ exists and has $\Rm{1}(\lamone^{*})=\level$, and $\Fr^{*}=\Fr(\lamone^{*})$ is the largest first-attempt rate of any feasible rule because $\Rm{\horizon}\ge\Rm{1}$ for every $\lamrest$.
At $\Fr^{*}$ sticky refusal has $\Am{\horizon}=\Fr^{*}$ and $\Rm{\horizon}=\Rm{1}=\level$.
If every $\lamrest$ that accepts additional sessions at $\lamone^{*}$ has $\Rm{\horizon}>\level$, no other rule at $\lamone^{*}$ is feasible, so the end point is sticky refusal.
If some $\lamrest$ accepts additional sessions at $\lamone^{*}$ with $\Rm{\horizon}\le\level$, that rule is feasible with the same $\Fr^{*}$ and a larger $\Am{\horizon}$, so the end point is not sticky refusal.
\end{proof}

\begin{proposition}[One-step posterior rule]
\label{prop:onestep}
Let $\mathcal{I}$ be the information available at an attempt, $\post^{\ast}=\Prob(\corr=1\mid\mathcal{I})$ and $t\ge0$.
Among $\mathcal{I}$-measurable acceptance probabilities $\phi$ with values in $[0,1]$ and $\E[\phi\,(1-\post^{\ast})]\le t$, the accepted mass $\E[\phi]$ is maximized by a threshold rule on $\post^{\ast}$, randomized on the set where $\post^{\ast}$ equals the threshold.
\end{proposition}

\begin{proof}
If $\phi\equiv1$ meets the constraint it is optimal.
If $t=0$, every admissible $\phi$ vanishes where $\post^{\ast}<1$, and $\ind{\post^{\ast}=1}$ is optimal.
Otherwise $0<t<\E[1-\post^{\ast}]$.
The map $\gamma\mapsto\E[\ind{\post^{\ast}>\gamma}(1-\post^{\ast})]$ is non-increasing and right-continuous, equals $\E[1-\post^{\ast}]>t$ for $\gamma<0$ and tends to $0$ as $\gamma\to1$, so let $\gamma\in[0,1)$ be the smallest value at which it is at most $t$.
By minimality of $\gamma$, $\E[\ind{\post^{\ast}\ge\gamma}(1-\post^{\ast})]=\lim_{\gamma'\uparrow\gamma}\E[\ind{\post^{\ast}>\gamma'}(1-\post^{\ast})]\ge t$, so a constant value of $\phi^{*}$ on $\{\post^{\ast}=\gamma\}$, with $\phi^{*}=\ind{\post^{\ast}>\gamma}$ off this set, achieves $\E[\phi^{*}(1-\post^{\ast})]=t$.
With $\mu=1/(1-\gamma)$, the rule $\phi^{*}$ equals $1$ where $1-\mu(1-\post^{\ast})>0$ and $0$ where it is negative, so $(\phi^{*}-\phi)(1-\mu(1-\post^{\ast}))\ge0$ pointwise for every $\phi$.
Taking expectations, every admissible $\phi$ satisfies
\[
\E[\phi^{*}]-\E[\phi]\ge\mu\big(t-\E[\phi(1-\post^{\ast})]\big)\ge0,
\]
which is the Neyman--Pearson lemma.
\end{proof}

A learned posterior is a plug-in for the rule of \cref{prop:onestep}.
It need not optimize the session objective, whose Lagrangian relaxation is an optimal stopping problem~\cite{chow1971great} with thresholds that may depend on the attempt index, since refusing keeps the option of accepting a later attempt.
\method{} therefore gives the posterior the attempt index as a feature.

\begin{remark}[Information sets]
\label{rem:inclusion}
Under \cref{as:first,as:cap}, let $\Icur$ contain the current attempt's features, the attempt index and the rule's own session coin, and let $\Ihist$ add the refused history.
Every rule measurable on $\Icur$ is measurable on $\Ihist$, so at population level and matched $(\Fr,\level)$ the supremum of $\Am{\horizon}$ over $\Ihist$-rules is at least that over $\Icur$-rules.
Memoryless rules and \method{}, whose posterior reads only the current attempt's features and the attempt index, are $\Icur$-rules, and adding the refused-history block (\cref{tab:ablation}) gives an $\Ihist$-rule.
\end{remark}

\begin{remark}[Finite-sample mixtures]
\label{rem:finite}
On the event of \cref{thm:validity}, which has probability at least $1-\conf$, or $1-2\conf$ with the raw-score fallback, every rule certified in one run of the procedure is feasible, so by \cref{rem:mixtures} every per-session mixture of these rules is feasible as well.
Across $\ell$ separately calibrated runs the union bound gives $1-\ell\conf$, or $1-2\ell\conf$ with the raw-score fallback.
\end{remark}

\section{Experiments}
\label{sec:experiments}

\begin{table}[t]
\centering
\caption{Named methods on ParaRel ($\alpha=0.10$, $M=5$), means over five fitting seeds and then over ten models.}
\label{tab:baselines}
{\footnotesize\setlength{\tabcolsep}{3pt}\begin{tabular}{lccccc}
\toprule
rule & $\max_{m\le M} R_m$ & viol. & $F$ & $A_M$ & valid \\
\midrule
Per-query CRC~\cite{angelopoulos2024conformal,abbasiyadkori2024conformal} & .220$^{\times}$ & 1.000 & .293 & .508 & no \\
Bonferroni ($\alpha/M$) & .052 & .000 & .103 & .198 & yes \\
SGR ($r^*{=}\alpha$, PA)~\cite{geifman2017selective}$^{\dagger}$ & .006 & .000 & .047 & .069 & yes \\
SGR-joint (PA, best of 3) & .144$^{\times}$ & .976 & .329 & .464 & no \\
CSA per query~\cite{khosravi2026conformal}$^{\ddagger}$ & .000 & .000 & .000 & .000 & yes \\
CSA, session level & .036 & .000 & .079 & .154 & yes \\
PA score, user~\cite{xin2026paraphrase} & .088 & .060 & .204 & .317 & yes \\
Sticky refusal & .088 & .057 & .273 & .273 & yes \\
Fixed threshold, all $m$ & .087 & .047 & .153 & .282 & yes \\
Two thr., raw score & .087 & .042 & .204 & .281 & yes \\
Posterior, retries only & .088 & .056 & .204 & .357 & yes \\
Two thr., learned post. & .087 & .050 & .198 & .395 & yes \\
\midrule
\method{} (ours) & .087 & .054 & .198 & \textbf{.397} & yes \\
\bottomrule
\end{tabular}
\par\smallskip\parbox{\linewidth}{Rules with a first-attempt target at $w=0.5$, the others at their own operating point. $\max_{m\le M}R_m$: largest realized session risk. viol.: fraction of $400$ calibration draws whose rule has a test estimate of $R_M$ above $\alpha$. $F$: first-attempt rate. $A_M$: answered sessions. Valid: $\max_m R_m\le\alpha$ and violation frequency at most $\delta=0.1$ on every model. CRC: conformal abstention. CSA: conformal selective acting. PA: paraphrase-aware proxy. SGR-joint: best of three scores by $A_M$. Two thr.: two thresholds. Sticky refusal, the fixed threshold, both two-threshold rules and the posterior on retries only are the memoryless session rules and follow the end-to-end calibration of multi-stage pipelines~\cite{xu2026bcea,angelopoulos2025learn}. $^{\times}$: above $\alpha$ on some model. $^{\dagger}$: certifies no threshold on some models, which are left out of the means. $^{\ddagger}$: certifies no threshold on any model and answers nothing, so it meets the validity condition only trivially.}
}
\end{table}

\begin{table*}[t]
\centering
\caption{Main results on ParaRel ($\alpha=0.10$, $M=5$). CRC $R_5$: per-query rule's accepted-wrong mass within five attempts. Realized session risk, first-attempt rate $F$ and answered sessions $A_M$ of \method{} at $w=0.5$. $\Delta$: gain in $A_M$ at matched $F$ (mean over $w\in\{0.25,0.5,0.75\}$) over the raw-score envelope (raw: certified compared rules with a raw first-attempt score) or the posterior envelope, which adds the rules with the learned first-attempt posterior (post), with 95\% intervals over splits, five fitting seeds and an intent-pool bootstrap. For the relation-free variant, $\Delta_{\mathrm{raw}}$ is $0.018$ to $0.043$ with $10$ of $10$ intervals above zero, and $\Delta_{\mathrm{post}}$ is below zero on $10$ of $10$ models and its interval on $7$ of $10$.}
\label{tab:main}
{\footnotesize\setlength{\tabcolsep}{12pt}\begin{tabular}{lcccccc}
\toprule
model & CRC $R_5$ & $\max_m R_m$ & $F$ & $A_M$ & $\Delta_{\mathrm{raw}}$ [95\%] & $\Delta_{\mathrm{post}}$ [95\%] \\
\midrule
Qwen2.5-3B & 0.219 & 0.087 & 0.19 & 0.38 & +.032 [+.022, +.042] & -.003 [-.006, -.001] \\
Qwen3-4B & 0.232 & 0.087 & 0.16 & 0.36 & +.038 [+.026, +.050] & -.002 [-.005, +.001] \\
\midrule
Qwen3-8B & 0.219 & 0.087 & 0.17 & 0.37 & +.033 [+.021, +.046] & -.004 [-.006, -.001] \\
Qwen2.5-7B & 0.213 & 0.087 & 0.21 & 0.39 & +.038 [+.028, +.047] & -.001 [-.005, +.003] \\
OLMo-2-7B & 0.236 & 0.087 & 0.19 & 0.37 & +.019 [+.007, +.030] & -.005 [-.007, -.002] \\
Mistral-7B & 0.215 & 0.088 & 0.22 & 0.44 & +.036 [+.022, +.051] & -.001 [-.005, +.004] \\
Granite-3.3-8B & 0.239 & 0.087 & 0.16 & 0.39 & +.034 [+.019, +.050] & -.003 [-.007, +.001] \\
\midrule
OLMo-2-13B & 0.213 & 0.088 & 0.23 & 0.40 & +.019 [+.009, +.029] & -.003 [-.007, +.000] \\
Qwen3-14B & 0.212 & 0.087 & 0.20 & 0.41 & +.044 [+.032, +.056] & -.002 [-.006, +.001] \\
Phi-4 & 0.207 & 0.087 & 0.25 & 0.46 & +.030 [+.019, +.041] & -.002 [-.007, +.003] \\
\bottomrule
\end{tabular}
}
\end{table*}

\subsection{Setup}
\label{sec:exp-settings}

\noindent\textbf{Benchmarks and labels.}
ParaRel~\cite{elazar2021measuring} provides human-written cloze templates for relational facts, of which we use the $13$ relations with a single-entity answer ($7{,}059$ facts, $68{,}372$ prompts).
An answer is correct if its normalized form matches the gold object or a Wikidata alias, or if one of these appears as a whole word in an answer of at most twelve words that names no other candidate of the relation.
For PopQA (long-tail entity questions~\cite{mallen2023when}), Qwen2.5-7B-Instruct writes ten paraphrases per question under a fixed prompt and seed, a filter keeps those that preserve the entity and the relation, and the $3{,}870$ questions with at least $8$ retained paraphrases are used.
NQ-open~\cite{kwiatkowski2019natural,lee2019latent} contributes the $3{,}610$ validation questions, paraphrased by the same pipeline with a key-term filter.
On both, an answer is correct if it contains as a whole word an alias that does not occur in the question, and the $26$ NQ-open questions without a usable alias and the $365$ with fewer than $8$ paraphrases are excluded, leaving $3{,}219$.
All rules share the labels.
A session presents the paraphrases of one intent in a uniformly random order, and the user keeps the first accepted answer and stops after at most $\horizon=5$ attempts.

\noindent\textbf{Models.}
We use ten open instruction-tuned models from five families: Qwen3-4B, 8B and 14B~\cite{yang2025qwen3}, Qwen2.5-3B and 7B~\cite{qwen2024qwen25}, OLMo-2-7B and 13B~\cite{olmo2025olmo2}, Mistral-7B-v0.3~\cite{jiang2023mistral}, Granite-3.3-8B~\cite{graniteteam2024granite} and Phi-4~\cite{abdin2024phi4}.
Qwen3-8B, OLMo-2-7B and Mistral-7B are the development models on which the method and its defaults were designed.
Granite-3.3-8B and Phi-4 were inspected once in an earlier pilot, after which the label rule and the sample-consistency block were written, and the other five models are held out from every choice.

\noindent\textbf{Scoring pass.}
Every rule reads one vLLM~\cite{kwon2023efficient} scoring pass per prompt, with thinking modes disabled.
It yields the greedy answer (at most 16 new tokens) with its token log-probabilities, five answers sampled at temperature $1.0$, whose agreement gives sample consistency~\cite{kuhn2023semantic,farquhar2024detecting}, a true-or-false self-judgment~\cite{kadavath2022language} read from the top-20 log-probabilities, the last-layer hidden state and a sentence embedding of the prompt template~\cite{xiao2024cpack}.

\noindent\textbf{Posterior.}
The posterior $\post_j$ is an $\ell_2$-regularized logistic regression (penalty $1$, $30$ iterations) on the standardized features of \cref{sec:method}.
The hidden-state probe is a two-layer network with 256 units trained with five-fold cross-fitting on the fitting pool, and the template embedding is reduced to $32$ principal components.
On ParaRel and PopQA the main configuration also reads the one-hot relation code, which a deployment does not observe, and the relation-free variant of \cref{sec:exp-main,sec:exp-ablation} drops it.
The training rows at attempt $j\ge2$ are the fitting-pool attempts whose earlier attempts were all refused by the fixed-threshold rule on the raw score, certified on the fitting pool at the same $\level$.
These choices affect responsiveness and not validity, since \cref{thm:validity} holds for any posterior fit on data independent of the calibration sessions.

\noindent\textbf{Calibration protocol.}
Each benchmark is split by intent into a fitting pool ($1{,}000$ intents on ParaRel, 800 on PopQA and NQ-open) for the posterior and the threshold grids, and a remainder.
From the remainder we draw $400$ random calibration sets of $\ncal=2{,}400$ complete sessions ($1{,}200$ on PopQA and NQ-open) with disjoint test sets.
Splitting by intent makes the sessions i.i.d.\ at the intent level, the hierarchical setting of~\cite{lee2026hierarchical,dunn2023distributionfree}.
Such complete sessions must be collected, as our paraphrase pools are, since production logs end at the first accepted answer.
The posterior is refit with five seeds, and every number is a mean over the $400$ splits, paired across rules, and over the seeds.
The first-attempt threshold $\lamone$ follows the rule $r(w)$ of \cref{sec:method} with $w\in\{0.25,0.5,0.75\}$, the compared rules with a raw first-attempt score and a first-attempt target use the same quantile of the raw score, those with the learned first-attempt posterior use $\lamone$ itself, and the retry grid holds $G=201$ quantiles of the posterior on the fitting pool.
The certificate uses $\level=0.10$ (and $0.05$ in \cref{sec:exp-theory}), $\conf=0.1$ and the Hoeffding--Bentkus p-value~\cite{bates2021distribution}.
At $\level=0.10$ it states that, with probability at least $1-2\conf$ over the calibration sessions (\cref{thm:validity}; $1-\conf$ for a fallback on the same statistic), at most ten of every hundred user sessions end with a wrong answer shown within the horizon on average.
At $\level=0.10$ the raw-score fallback of \cref{alg:serc} is entered on none of the splits of the main ParaRel experiments (full pools) and on at most $0.010$ and $0.030$ of the PopQA and NQ-open splits of any model.
On the small pools of the shift rows it is entered on some splits (\cref{tab:transfer-compact}).
When the fallback is entered, the deployed rule is the loosest certified raw-score sticky rule, or the all-refusing rule if none is certified, and \cref{thm:validity} covers \cref{alg:serc} with this fallback at confidence $1-2\conf$.

\noindent\textbf{Compared rules.}
We compare \method{} with every certified rule that uses the same scoring pass, the same calibration data and no oracle information.
Per-query rules are conformal abstention~\cite{angelopoulos2024conformal,abbasiyadkori2024conformal}, SGR~\cite{geifman2017selective} at the selective-risk target $r^\ast=\level$ and at the target implied by the per-query rule's first-attempt rate (SGR-joint), the Bonferroni rule (conformal abstention at $\level/\horizon$) and conformal selective acting~\cite{khosravi2026conformal}.
The memoryless session rules apply the end-to-end calibration of multi-stage pipelines~\cite{xu2026bcea,angelopoulos2025learn} to the user's retries, with the same fixed-sequence test on the same session loss: sticky refusal, a fixed threshold and two thresholds, each on the raw score or on the learned first-attempt posterior, and per-attempt posteriors used on retries only.
The user-level paraphrase-aware score~\cite{xin2026paraphrase} aggregates the PA proxy over the attempts so far, and the session-level adaptation of selective acting runs one e-process round per calibration session.
The PA proxy is adapted from the authors' released code~\cite{xin2026paraphrase}, conformal selective acting uses the e-process of the authors' released code~\cite{khosravi2026conformal}, and the other rules are our implementations.
Code and calibration scripts will be released with the paper.

\noindent\textbf{Metrics.}
Validity is the realized $\Rm{m}$, $m\le\horizon$, on the test sessions and the violation frequency, the fraction of calibration draws whose certified rule has a test estimate of $\Rm{\horizon}$ above $\level$, sampling error of the test split included.
Responsiveness (\cref{def:good}) is compared through the gain in $\Am{\horizon}$ at matched $\Fr$ over an envelope, the upper concave envelope of the certified operating points of a group of compared session rules, which estimates the session frontier of \cref{def:frontier}.
The raw-score envelope covers the memoryless session rules with a raw first-attempt score, the user-level paraphrase-aware score, the Bonferroni rule and the session-level selective acting, and the gain over it is $\Delta_{\mathrm{raw}}$.
The posterior envelope adds the memoryless rules with the learned first-attempt posterior, and the gain over it is $\Delta_{\mathrm{post}}$, which compares \method{} with memoryless rules that share its first-attempt statistic.
Gains carry a $95\%$ interval whose variance adds the paired-split variance, an intent-pool half-sampling bootstrap and the between-seed variance, with a Satterthwaite $t$ quantile.
Cells in which a rule certifies no threshold (first-attempt rate below $0.01$) are degenerate and excluded from averages.

\subsection{Main Results}
\label{sec:exp-main}

\cref{tab:baselines} places \method{} among the named methods.
Of the $12$ compared rules, $10$ are valid, one of them (conformal selective acting per query) only because it certifies no threshold on any model and answers nothing.
The per-query rule answers $0.508$ of the sessions, but its session risk averages $0.220$ and its violation frequency is $1.000$, and SGR-joint answers $0.464$ at a session risk of $0.144$.
The valid rules pay in answered sessions to different degrees: the Bonferroni rule answers $0.198$ of the sessions, sticky refusal $0.273$, the two-threshold rule on the raw score $0.281$ and the user-level paraphrase-aware score $0.317$.
\method{} answers $0.397$, on par with the two-threshold rule on the learned posterior ($0.395$), which shares its first-attempt statistic, and more than every valid rule with a raw first-attempt score.

In \cref{tab:main}, the realized session risk of \method{} stays at or below $0.088$ for every $m\le\horizon$ on every model.
Its violation frequency, averaged over five fitting seeds, stays below $\conf$ at every first-attempt rate (at most $0.068$, and $0.045$ to $0.063$ at $w=0.5$).
At the same first-attempt rate, \method{} answers $0.019$ to $0.044$ more sessions than the raw-score envelope, and the intervals exclude zero on $10$ of $10$ models.
The relation-free variant, which needs no relation label at deployment but still reads the hidden-state probe, gains $0.018$ to $0.043$ with $10$ of $10$ intervals above zero.
Among the sessions it answers at $w=0.5$, the error rate of \method{} is $0.19$ to $0.25$, against $0.37$ to $0.49$ for the per-query rule on the same sessions (\cref{fig:revisiting}, right).

\begin{table}[t]
\centering
\caption{Model-written paraphrases ($\alpha=0.10$, $M=5$, ten models, five fitting seeds): range of the per-query rule's $R_5$, largest realized session risk and violation frequency of \method{} at $w=0.5$, range of $\Delta_{\mathrm{raw}}$ (mean over three first-attempt rates) and the number of its 95\% intervals above and below zero.}
\label{tab:datasets-compact}
{\footnotesize\setlength{\tabcolsep}{2pt}\begin{tabular}{lccccc}
\toprule
& CRC $R_5$ & $\max_m R_m$ & viol. & $\Delta_{\mathrm{raw}}$ & $>0$/$<0$ \\
\midrule
PopQA & .199--.273 & .083 & .055 & -.010 to +.003 & 0/3 \\
NQ-open & .203--.280 & .083 & .085 & -.013 to +.016 & 1/1 \\
\bottomrule
\end{tabular}
}
\end{table}

On PopQA and NQ-open (\cref{tab:datasets-compact}), whose paraphrases are written by a model from a fixed prompt, the certificate holds on every model.
The largest realized session risk on any model is $0.083$ on PopQA and $0.083$ on NQ-open, and \method{} answers about as many sessions as the raw-score envelope (fewer on $3$ of $10$ models on PopQA and $1$ on NQ-open, whose intervals lie below zero, the smallest gain being $-0.013$).
The gains are $-0.010$ to $0.003$ on PopQA and $-0.013$ to $0.016$ on NQ-open, so the utility claim concerns human-written rewordings and the validity claim all three benchmarks.

The posterior envelope is higher than the raw-score envelope, and on every model (\cref{tab:main}, $\Delta_{\mathrm{post}}$) \method{} lies within $0.005$ of it on average over the three first-attempt rates.
Both \method{} and the posterior rules of this envelope threshold current-attempt posteriors built from the same features, plug-ins for the one-step rule of \cref{prop:onestep}.

\subsection{Theory Meets Data}
\label{sec:exp-theory}

\begin{figure*}[t]
\centering
\includegraphics[width=\linewidth]{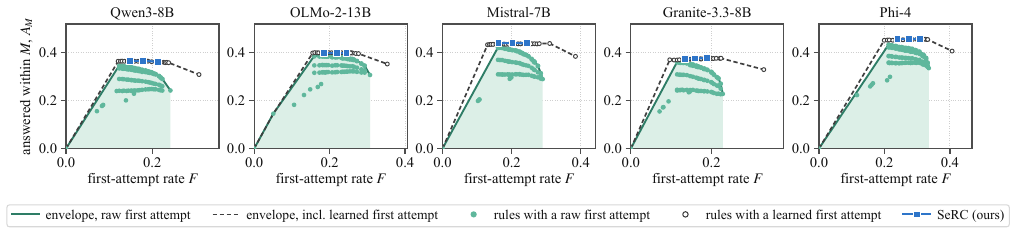}
\caption{Session frontier on ParaRel, estimated on the certified operating points ($\alpha=0.10$, $M=5$, one model per family): $F$ vs.\ $A_M$. Filled points, solid line: certified rules with a raw first-attempt score and their upper concave envelope. Hollow points, dashed line: rules with the learned first-attempt posterior and the envelope of both groups. Squares: \method{} at three first-attempt rates. Shaded: region under the raw-score envelope. Means over 400 splits, one fitting seed.}
\label{fig:frontier}
\end{figure*}

\noindent\textbf{Validity.}
We check \cref{thm:validity} at $\conf\in\{0.05,0.1,0.2\}$ and $\ncal\in\{1{,}200,\,2{,}400,\,3{,}600\}$ on ParaRel (mean over ten models and three first-attempt rates).
The violation frequency stays at or below $\conf$ in $8$ of the $9$ cells and reaches at most $0.112$ at $\conf=0.2$.
The remaining cell is at $0.053$ ($\conf=0.05$, $\ncal=3{,}600$).
The frequency is estimated on the test split of each draw, which shrinks as the calibration set takes more of the pool, so its sampling error grows with $\ncal$.
At $\level=0.05$, the realized session risk stays at or below $0.042$, $0.038$ and $0.038$ on ParaRel, PopQA and NQ-open, and on ParaRel $\Delta_{\mathrm{raw}}$ is $0.013$ to $0.036$ with $10$ of $10$ intervals above zero.

\noindent\textbf{Inflation.}
For an intent with a pool of $K$ paraphrases of which $k_a$ are accepted and $k_b$ accepted and wrong, the first-accepted loss averaged over uniformly random orders is $(k_b/k_a)\big(1-\binom{K-k_a}{m}/\binom{K}{m}\big)$ for $m\le K$.
In a uniformly random order, some accepted paraphrase falls among the first $m$ positions with probability $1-\binom{K-k_a}{m}/\binom{K}{m}$, and the first accepted paraphrase is uniform among the $k_a$ accepted ones independently of its position, so it is wrong with probability $k_b/k_a$, which gives the formula (zero when $k_a=0$).
Averaged over intents it is the order-averaged identity, the finite-pool counterpart of \cref{eq:inflation}.
On ParaRel pools of ten paraphrases it matches the measured $\Rm{5}$ of the per-query rule within $0.008$ in every non-degenerate (model, score) cell.

\noindent\textbf{Frontier.}
\Cref{fig:frontier} draws the two envelopes, estimates of the session frontier of \cref{def:frontier}, for one model per family.
The rules with the learned first-attempt posterior form a higher envelope, and the three points of \method{} lie above the raw-score envelope and close to the posterior envelope.
On every model the certified rule with a raw first-attempt score and the largest first-attempt rate is sticky refusal ($A_M=F$), the end point of \cref{prop:maxF} when no retry threshold at $\lamone^{*}$ is feasible.
The compared two-threshold rules run only at $w\le0.75$, below this rate, so the data do not test that condition.
The envelopes use certified rules only.
By \cref{rem:mixtures,rem:finite} a mixture of rules certified in $\ell$ separate runs of the procedure of \cref{thm:validity} is feasible with probability at least $1-2\ell\conf$ ($1-\ell\conf$ when no run uses a fallback on a different statistic), and no such statement covers the other compared rules or mixtures with an infeasible rule, so the envelopes estimate the frontier and are not certificates.
The linear-programming frontier of per-session mixtures of the memoryless rules lies up to $0.028$ in $A_M$ above the envelope of their in-sample feasible points (empirical $R_M\le\level$ without the test), but on the test split its points reach a realized risk of $0.135$ and the envelope points $0.130$.

\subsection{Ablations and Robustness}
\label{sec:exp-ablation}

\begin{table}[t]
\centering
\caption{Ablation on ParaRel ($\alpha=0.10$): gain of \method{} over the posterior envelope at matched first-attempt rate (mean over three rates) when one posterior component is removed. Columns: three development models and the mean over the seven models of the Qwen3 size series and the 7 to 8B tier, fixed in advance.}
\label{tab:ablation}
{\footnotesize\setlength{\tabcolsep}{3pt}\begin{tabular}{lcccc}
\toprule
variant & Qwen3 & OLMo-2 & Mistral & mean (7) \\
\midrule
\method{} (full) & -0.003 & -0.004 & -0.000 & -0.002 \\
$-$ sample consistency & -0.013 & -0.013 & -0.003 & -0.009 \\
$-$ relation feature & -0.008 & -0.006 & -0.007 & -0.006 \\
$-$ attempt index & -0.003 & -0.002 & +0.001 & -0.001 \\
$-$ template embedding & +0.007 & +0.006 & +0.002 & +0.004 \\
$-$ hidden-state probe & -0.031 & -0.023 & -0.032 & -0.027 \\
$-$ selection-aware rows & +0.000 & +0.001 & -0.001 & +0.000 \\
$+$ refused-history block & +0.002 & -0.003 & -0.000 & +0.002 \\
\bottomrule
\end{tabular}
}
\end{table}

\noindent\textbf{Posterior components.}
Removing the hidden-state probe in \cref{tab:ablation} lowers the gain over the posterior envelope from $-0.002$ to $-0.027$ on average (to $-0.039$ on the worst model) and removing sample consistency lowers it to $-0.009$, so these two features carry the posterior.
Removing the relation feature lowers it to $-0.006$, removing the attempt index changes it by less than $0.002$ (to $-0.001$), and removing the template embedding raises it to $+0.004$.
Two rows test session memory: fitting the posterior on all attempts instead of those a refusal lets through moves the gain to $0.000$, and adding the block of refused-history features moves the mean gain from $-0.002$ to $0.002$, each a change within $0.004$ of the full model.

\noindent\textbf{Without hidden states.}
A deployment without access to hidden states, such as an API model that exposes token log-probabilities, drops the probe and keeps the other features.
On the seven ablation models this variant keeps the realized session risk at or below $0.088$ on ParaRel, $0.083$ on PopQA and $0.084$ on NQ-open, as \cref{thm:validity} predicts.
Its gain over the envelope of the full method, which includes memoryless rules that read the probe, falls from $-0.002$ to $-0.027$ on ParaRel, from $-0.009$ to $-0.019$ on PopQA and from $-0.010$ to $-0.017$ on NQ-open.

\begin{table}[t]
\centering
\caption{Transfer across paraphrase processes ($\alpha=0.10$, $M=5$, $w=0.5$, mean over five fitting seeds). The small-pool standard rule is deployed on the shifted paraphrases of the same test intents.}
\label{tab:transfer-compact}
{\footnotesize\setlength{\tabcolsep}{3pt}\begin{tabular}{lccccc}
\toprule
shift & $\max_m R_m$ & max & viol.$>\delta$ & $\Delta R_M$ & fallb. \\
\midrule
Generator, NQ-open & .066 & .071 & 2/5 & +.005 & .006 \\
Adaptive, ParaRel & .085 & .101$^{\times}$ & 7/10 & +.010 & .002 \\
Adaptive, NQ-open & .078 & .088 & 6/10 & +.006 & .000 \\
\bottomrule
\end{tabular}
\par\smallskip\parbox{\linewidth}{Standard rule: \method{} fit on $300$ intents and certified on the standard paraphrases of half the remaining intents. Generator: OLMo-2 instead of Qwen2.5 paraphrases of $736$ NQ-open questions. Adaptive: adaptive rephrasing of $1{,}360$ ParaRel facts and $1{,}200$ NQ-open questions. Columns, on the shifted side: realized $\max_m R_m$ (mean and largest over models, $^{\times}$: above $\alpha$), the number of models whose violation frequency exceeds $\delta=0.1$, the mean shifted-minus-standard change $\Delta R_M$, and the mean fraction of splits in which the deployed rule comes from the raw-score fallback (fallb.).}
}
\end{table}

\noindent\textbf{Transfer across paraphrase processes.}
When the deployed paraphrase process differs from that of calibration, which \cref{as:calib} excludes, \cref{tab:transfer-compact} evaluates the small-pool standard rule calibrated on the standard paraphrases of the same intents.
The adaptive rewriter (Qwen2.5-7B-Instruct) conditions each wording on the previous attempts and a fixed refusal message, without the gold answer or any score, and a gold-free judge (OLMo-2-13B-Instruct) drops intents with a meaning-changing attempt, the rest audited by hand.
Under the generator shift the realized risk reaches $0.071$ on the worst model and rises by at most $0.010$ on any model (mean $+0.005$, \cref{tab:transfer-compact}).
Under adaptive rephrasing it rises on any model by up to $0.026$ on ParaRel and $0.016$ on NQ-open (means $+0.010$ and $+0.006$), while the per-query rule on the same sessions reaches $1.9$ to $3.6$ times $\level$.
The violation frequency exceeds $\conf$ on $2$ of $5$ models under the generator shift and on $7$ (ParaRel) and $6$ (NQ-open) of $10$ models under adaptive rephrasing, with up to $0.502$ on ParaRel, where the realized risk exceeds $\level$ on $1$ model (up to $0.101$).
For the transferred rule the fallback is entered on a mean fraction over models of at most $0.006$ of the splits.
A deployment that faces adaptive users therefore needs calibration sessions from that rewording process, as \cref{as:calib} states.

\noindent\textbf{Intent population.}
Calibrating and deploying on disjoint relations~\cite{kamath2020selective}, which \cref{as:calib} also excludes, keeps the mean realized risk on ParaRel at or below $0.092$ but moves the per-model violation frequency to $0.258$ to $0.351$, and on PopQA the realized risk reaches $0.120$.
The certificate is about the intent population it was calibrated on.
A statement per group, such as a relation, follows from running the test on each group's own calibration sessions at confidence $1-\conf/n_{\mathrm{g}}$ for $n_{\mathrm{g}}$ groups, as group-conditional risk control does for single queries~\cite{salem2026hgcrc}.

\noindent\textbf{Order and horizon.}
Redrawing the paraphrase order for every split and intent changes the per-model gain by at most $0.003$.
Applied beyond the horizon it was certified for, the rule's realized risk at $m=6,\dots,10$, averaged over the three first-attempt rates, exceeds $\level$ on $10$ of the $10$ models (up to $0.119$), so the cap of \cref{as:cap} is needed.

\noindent\textbf{Labels and hyper-parameters.}
Rerunning the comparison at one fitting seed with the exact-match rule, a stricter rule, the multi-valued relations removed or three NQ-open alias variants keeps $\max_m\Rm{m}$ at or below $0.088$, with $\Delta_{\mathrm{raw}}$ between $0.005$ and $0.044$ on ParaRel and between $-0.012$ and $0.015$ on NQ-open.
A hand audit of the labels that change from exact match to the primary rule judged $0.76$ to $0.98$ of them correct on $5$ models.
Varying the $\ell_2$ penalty, the embedding dimension, the fitting-pool size, $\horizon$ and $\conf$ one at a time on the development models at one fitting seed moves $\Delta_{\mathrm{post}}$ within $-0.006$ to $0.008$ and keeps $\max_m\Rm{m}$ at or below $0.090$.

\noindent\textbf{Efficiency.}
Calibration over all three first-attempt rates takes $0.005$ to $0.028$ seconds on one CPU core for $\ncal$ from 600 to $3{,}600$ on two models (Qwen3-8B and Mistral-7B).
Per attempt, every compared rule reads the same scoring pass, of which a rule on the maximum token probability alone would need only the greedy answer.
The probe, PCA and logistic evaluation of \method{} add about $0.15$\,ms CPU time.

\noindent\textbf{Further compared rules.}
Conditional-error certificates bound the error among the accepted answers of single queries~\cite{wang2025coin,dong2026cic,wang2025lec,lin2026acrcqa}, and SGR represents this family.
At $r^\ast=\level$, SGR certifies a threshold on $1$ of $10$ models with the maximum token probability, on $0$ with P(True) and on $9$ with the PA proxy, the row of \cref{tab:baselines}.
SGR-joint has a mean violation frequency of $0.890$ to $0.976$ across its three scores, and conformal selective acting per query certifies a threshold on $0$ of $10$ models.
By \cref{cor:inflation}, the session risk of a single-threshold rule tends to the intent-averaged conditional error, which by \cref{prop:uncapped} single-attempt data do not determine: a law with half of the intents at $\acc=1$, $\wrong=0$ and half at $\acc=\wrong=\varepsilon$ has single-attempt joint and conditional error at most $\varepsilon$ but $\lim_m\Rm{m}=\nicefrac12$, so a single-attempt certificate at $\level$, joint or conditional, need not keep the session risk at $\level$.

\noindent\textbf{Reference rows and diagnostic.}
Oracle rows threshold an attempt-specific posterior that uses information about the intent that a deployment does not observe.
Given that information they answer $0.008$ to $0.045$ more sessions than \method{} at $w=0.5$ on the $7$ models of the diagnostic subset, and they are not ranked.
On the reach set of \method{} at attempt $j$, the diagnostic $\Dg_j$, the mean squared difference between $\post_j$ and the retry posterior of the memoryless comparison rule, stays below $0.0025$ on the same $7$ models.
The posterior with the refused-history block differs from $\post_j$ by at most $0.0105$ (mean $0.0045$), in line with the small effect of that block in \cref{tab:ablation}.
By \cref{rem:inclusion} the history cannot lower the population frontier, and on these data it adds little to it.

\section{Conclusion}
\label{sec:conclusion}

We studied certified selective answering for users who reword a refused question and keep the first answer shown, a setting where the risk of that answer grows with the number of attempts by an explicit law.
We proposed \method{}, which certifies the first accepted answer of a session for every way a user may stop.
Across ten open models and three paraphrase benchmarks, \method{} kept the target risk at every number of attempts on the intent population and under the rewording process it was calibrated on.
On human-written rewordings it answered more sessions than memoryless rules on the raw confidence score at the same first-attempt rate, by $1.9$ to $4.4$ percentage points across models at $\alpha=0.10$.

\bibliographystyle{IEEEtran}
\bibliography{refs}

@IEEEtranBSTCTL{IEEEexample:BSTcontrol,
  CTLuse_forced_etal       = "yes",
  CTLmax_names_forced_etal = "6",
  CTLnames_show_etal       = "1",
}

@article{xu2026bcea,
  author       = {Jian Xu and Yanning Wu and Delu Zeng and John Paisley and Qibin Zhao},
  title        = {{Look Again Before You Abstain: Budgeted Conformal Evidence Acquisition for Reliable Vision-Language Models}},
  journal      = {arXiv preprint arXiv:2606.16667},
  year         = {2026},
  eprint       = {2606.16667},
  archivePrefix= {arXiv},
}

@inproceedings{varshney2023postabstention,
  author       = {Neeraj Varshney and Chitta Baral},
  title        = {{Post-Abstention: Towards Reliably Re-Attempting the Abstained Instances in QA}},
  booktitle    = {Proceedings of the 61st Annual Meeting of the Association for Computational Linguistics (Volume 1: Long Papers)},
  pages        = {967--982},
  publisher    = {Association for Computational Linguistics},
  year         = {2023},
  eprint       = {2305.01812},
  archivePrefix= {arXiv},
}

@article{zhou2026micp,
  author       = {Xiaofan Zhou and Huy Nguyen and Bo Yu and Chenxi Liu and Lu Cheng},
  title        = {{Adaptive Stopping for Multi-Turn LLM Reasoning}},
  journal      = {arXiv preprint arXiv:2604.01413},
  year         = {2026},
  eprint       = {2604.01413},
  archivePrefix= {arXiv},
}

@inproceedings{badshah2026judge,
  author       = {Sher Badshah and Ali Emami and Hassan Sajjad},
  title        = {{Judge, Retrieve, or Abstain: Uncertainty-Guarded LLM Judging with Provable Risk Guarantees}},
  booktitle    = {Conference on Language Modeling (COLM)},
  year         = {2026},
  eprint       = {2608.17994},
  archivePrefix= {arXiv},
}

@article{wu2026safe,
  author       = {Yuexin Wu and Vasile Rus},
  title        = {{Safe to Stop? Risk-Constrained Stopping for Sequential Clinical Diagnosis Agents}},
  journal      = {arXiv preprint arXiv:2609.09678},
  year         = {2026},
  eprint       = {2609.09678},
  archivePrefix= {arXiv},
  note         = {Also a {NeurIPS} 2026 {GenAI4Health} workshop poster},
}

@article{habib2026selectionsafe,
  author       = {Adria Binte Habib and Ibne Farabi Shihab},
  title        = {{Selection-Safe Conformal Early Exit: Distribution-Free Coverage under Adaptive Depth}},
  journal      = {arXiv preprint arXiv:2610.20773},
  year         = {2026},
  eprint       = {2610.20773},
  archivePrefix= {arXiv},
}

@article{mohandas2026chance,
  author       = {Sreenivasan Mohandas},
  title        = {{Chance-Constrained Inference for Hallucination Risk Control in Large Language Models}},
  journal      = {Transactions on Machine Learning Research},
  year         = {2026},
  eprint       = {2602.01637},
  archivePrefix= {arXiv},
}

@article{xin2026paraphrase,
  author       = {Jiayi Xin and Evan Qiang and Zihan Zhu and Xiang Li and Weijie J. Su and Qi Long},
  title        = {{Conformal Prediction with Paraphrase-Aware Scoring for LLM Uncertainty Quantification}},
  journal      = {arXiv preprint arXiv:2610.04239},
  year         = {2026},
  eprint       = {2610.04239},
  archivePrefix= {arXiv},
  note         = {{NeurIPS} 2026 poster},
}

@article{abbasiyadkori2024conformal,
  author       = {Abbasi-Yadkori, Yasin and Ilja Kuzborskij and David Stutz and Andr{\'a}s Gy{\"o}rgy and
              Adam Fisch and Arnaud Doucet and Iuliya Beloshapka and Wei-Hung Weng and Yao-Yuan Yang and
              Csaba Szepesv{\'a}ri and Ali Taylan Cemgil and Nenad Tomasev},
  title        = {{Mitigating LLM Hallucinations via Conformal Abstention}},
  journal      = {arXiv preprint arXiv:2405.01563},
  year         = {2024},
  eprint       = {2405.01563},
  archivePrefix= {arXiv},
}

@article{khosravi2026conformal,
  author       = {Hamed Khosravi and Xiaoming Huo},
  title        = {{Conformal Selective Acting: Anytime-Valid Risk Control for RLVR-Trained LLMs}},
  journal      = {arXiv preprint arXiv:2605.20270},
  year         = {2026},
  eprint       = {2605.20270},
  archivePrefix= {arXiv},
}

@article{lee2025online,
  author       = {Minjae Lee and Yoonjae Jung and Sangdon Park},
  title        = {{Online Conformal Abstention Under Adversarial Bandit Feedback}},
  journal      = {arXiv preprint arXiv:2506.14067},
  year         = {2025},
  eprint       = {2506.14067},
  archivePrefix= {arXiv},
  note         = {Accepted to {NeurIPS} 2026},
}

@inproceedings{hughes2025bestofn,
  author       = {John Hughes and Sara Price and Aengus Lynch and Rylan Schaeffer and Fazl Barez and
              Sanmi Koyejo and Henry Sleight and Erik Jones and Ethan Perez and Mrinank Sharma},
  title        = {{Best-of-N Jailbreaking}},
  booktitle    = {Advances in Neural Information Processing Systems (NeurIPS)},
  year         = {2025},
  eprint       = {2412.03556},
  archivePrefix= {arXiv},
}

@article{nahar2026unable,
  author       = {Mahjabin Nahar and Eun-Ju Lee and Yujin Heo and Dongwon Lee},
  title        = {{When AI Says "I Am Unable to Answer": Understanding User Responses to AI Refusals}},
  journal      = {arXiv preprint arXiv:2609.16191},
  year         = {2026},
  eprint       = {2609.16191},
  archivePrefix= {arXiv},
}

@inproceedings{angelopoulos2024conformal,
  author       = {Anastasios N. Angelopoulos and Stephen Bates and Adam Fisch and Lihua Lei and Tal Schuster},
  title        = {{Conformal Risk Control}},
  booktitle    = {The Twelfth International Conference on Learning Representations},
  year         = {2024},
  eprint       = {2208.02814},
  archivePrefix= {arXiv},
}

@article{angelopoulos2025learn,
  author       = {Anastasios N. Angelopoulos and Stephen Bates and Emmanuel J. Cand{\`e}s and
              Michael I. Jordan and Lihua Lei},
  title        = {{Learn then Test: Calibrating Predictive Algorithms to Achieve Risk Control}},
  journal      = {The Annals of Applied Statistics},
  volume       = {19},
  number       = {2},
  pages        = {1641--1662},
  year         = {2025},
  eprint       = {2110.01052},
  archivePrefix= {arXiv},
}

@article{bates2021distribution,
  author       = {Stephen Bates and Anastasios N. Angelopoulos and Lihua Lei and Jitendra Malik and
              Michael I. Jordan},
  title        = {{Distribution-Free, Risk-Controlling Prediction Sets}},
  journal      = {Journal of the ACM},
  volume       = {68},
  number       = {6},
  pages        = {1--34},
  year         = {2021},
  eprint       = {2101.02703},
  archivePrefix= {arXiv},
}

@inproceedings{geifman2017selective,
  author       = {Yonatan Geifman and Ran El-Yaniv},
  title        = {{Selective Classification for Deep Neural Networks}},
  booktitle    = {Advances in Neural Information Processing Systems},
  volume       = {30},
  year         = {2017},
  eprint       = {1705.08500},
  archivePrefix= {arXiv},
}

@article{elazar2021measuring,
  author       = {Yanai Elazar and Nora Kassner and Shauli Ravfogel and Abhilasha Ravichander and Eduard Hovy and
              Hinrich Sch{\"u}tze and Yoav Goldberg},
  title        = {{Measuring and Improving Consistency in Pretrained Language Models}},
  journal      = {Transactions of the Association for Computational Linguistics},
  volume       = {9},
  pages        = {1012--1031},
  year         = {2021},
  eprint       = {2102.01017},
  archivePrefix= {arXiv},
}

@inproceedings{mallen2023when,
  author       = {Alex Mallen and Akari Asai and Victor Zhong and Rajarshi Das and Daniel Khashabi and
              Hannaneh Hajishirzi},
  title        = {{When Not to Trust Language Models: Investigating Effectiveness of Parametric and Non-Parametric Memories}},
  booktitle    = {Proceedings of the 61st Annual Meeting of the Association for Computational Linguistics (Volume 1: Long Papers)},
  pages        = {9802--9822},
  publisher    = {Association for Computational Linguistics},
  year         = {2023},
  eprint       = {2212.10511},
  archivePrefix= {arXiv},
}

@article{kwiatkowski2019natural,
  author       = {Tom Kwiatkowski and Jennimaria Palomaki and Olivia Redfield and Michael Collins and
              Ankur Parikh and Chris Alberti and Danielle Epstein and Illia Polosukhin and Jacob Devlin and
              Kenton Lee and Kristina Toutanova and Llion Jones and Matthew Kelcey and Ming-Wei Chang and
              Andrew M. Dai and Jakob Uszkoreit and Quoc Le and Slav Petrov},
  title        = {{Natural Questions: A Benchmark for Question Answering Research}},
  journal      = {Transactions of the Association for Computational Linguistics},
  volume       = {7},
  pages        = {453--466},
  year         = {2019},
  doi          = {10.1162/tacl_a_00276},
}

@inproceedings{lee2019latent,
  author       = {Kenton Lee and Ming-Wei Chang and Kristina Toutanova},
  title        = {{Latent Retrieval for Weakly Supervised Open Domain Question Answering}},
  booktitle    = {Proceedings of the 57th Annual Meeting of the Association for Computational Linguistics},
  pages        = {6086--6096},
  publisher    = {Association for Computational Linguistics},
  year         = {2019},
  eprint       = {1906.00300},
  archivePrefix= {arXiv},
}

@article{kadavath2022language,
  author       = {Saurav Kadavath and Tom Conerly and Amanda Askell and Tom Henighan and Dawn Drain and
              Ethan Perez and Nicholas Schiefer and Zac Hatfield-Dodds and Nova DasSarma and
              Eli Tran-Johnson and Scott Johnston and Sheer El-Showk and Andy Jones and Nelson Elhage and
              Tristan Hume and Anna Chen and Yuntao Bai and Sam Bowman and Stanislav Fort and Deep Ganguli and
              Danny Hernandez and Josh Jacobson and Jackson Kernion and Shauna Kravec and Liane Lovitt and
              Kamal Ndousse and Catherine Olsson and Sam Ringer and Dario Amodei and Tom Brown and
              Jack Clark and Nicholas Joseph and Ben Mann and Sam McCandlish and Chris Olah and Jared Kaplan},
  title        = {{Language Models (Mostly) Know What They Know}},
  journal      = {arXiv preprint arXiv:2207.05221},
  year         = {2022},
  eprint       = {2207.05221},
  archivePrefix= {arXiv},
}

@inproceedings{kuhn2023semantic,
  author       = {Lorenz Kuhn and Yarin Gal and Sebastian Farquhar},
  title        = {{Semantic Uncertainty: Linguistic Invariances for Uncertainty Estimation in Natural Language Generation}},
  booktitle    = {The Eleventh International Conference on Learning Representations},
  year         = {2023},
  eprint       = {2302.09664},
  archivePrefix= {arXiv},
}

@article{yang2025qwen3,
  author       = {An Yang and Anfeng Li and Baosong Yang and Beichen Zhang and Binyuan Hui and Bo Zheng and
              Bowen Yu and Chang Gao and Chengen Huang and Chenxu Lv and Chujie Zheng and Dayiheng Liu and
              Fan Zhou and Fei Huang and Feng Hu and Hao Ge and Haoran Wei and Huan Lin and Jialong Tang and
              Jian Yang and Jianhong Tu and Jianwei Zhang and Jianxin Yang and Jiaxi Yang and Jing Zhou and
              Jingren Zhou and Junyang Lin and Kai Dang and Keqin Bao and Kexin Yang and Le Yu and
              Lianghao Deng and Mei Li and Mingfeng Xue and Mingze Li and Pei Zhang and Peng Wang and
              Qin Zhu and Rui Men and Ruize Gao and Shixuan Liu and Shuang Luo and Tianhao Li and
              Tianyi Tang and Wenbiao Yin and Xingzhang Ren and Xinyu Wang and Xinyu Zhang and
              Xuancheng Ren and Yang Fan and Yang Su and Yichang Zhang and Yinger Zhang and Yu Wan and
              Yuqiong Liu and Zekun Wang and Zeyu Cui and Zhenru Zhang and Zhipeng Zhou and Zihan Qiu},
  title        = {{Qwen3 Technical Report}},
  journal      = {arXiv preprint arXiv:2505.09388},
  year         = {2025},
  eprint       = {2505.09388},
  archivePrefix= {arXiv},
}

@article{qwen2024qwen25,
  author       = {{Qwen} and An Yang and Baosong Yang and Beichen Zhang and Binyuan Hui and Bo Zheng and
              Bowen Yu and Chengyuan Li and Dayiheng Liu and Fei Huang and Haoran Wei and Huan Lin and
              Jian Yang and Jianhong Tu and Jianwei Zhang and Jianxin Yang and Jiaxi Yang and Jingren Zhou and
              Junyang Lin and Kai Dang and Keming Lu and Keqin Bao and Kexin Yang and Le Yu and Mei Li and
              Mingfeng Xue and Pei Zhang and Qin Zhu and Rui Men and Runji Lin and Tianhao Li and
              Tianyi Tang and Tingyu Xia and Xingzhang Ren and Xuancheng Ren and Yang Fan and Yang Su and
              Yichang Zhang and Yu Wan and Yuqiong Liu and Zeyu Cui and Zhenru Zhang and Zihan Qiu},
  title        = {{Qwen2.5 Technical Report}},
  journal      = {arXiv preprint arXiv:2412.15115},
  year         = {2024},
  eprint       = {2412.15115},
  archivePrefix= {arXiv},
}

@article{olmo2025olmo2,
  author       = {{Team OLMo} and Pete Walsh and Luca Soldaini and Dirk Groeneveld and Kyle Lo and Shane Arora and
              Akshita Bhagia and Yuling Gu and Shengyi Huang and Matt Jordan and Nathan Lambert and
              Dustin Schwenk and Oyvind Tafjord and Taira Anderson and David Atkinson and Faeze Brahman and
              Christopher Clark and Pradeep Dasigi and Nouha Dziri and Allyson Ettinger and
              Michal Guerquin and David Heineman and Hamish Ivison and Pang Wei Koh and Jiacheng Liu and
              Saumya Malik and William Merrill and Lester James V. Miranda and Jacob Morrison and
              Tyler Murray and Crystal Nam and Jake Poznanski and Valentina Pyatkin and Aman Rangapur and
              Michael Schmitz and Sam Skjonsberg and David Wadden and Christopher Wilhelm and
              Michael Wilson and Luke Zettlemoyer and Ali Farhadi and Noah A. Smith and Hannaneh Hajishirzi},
  title        = {{2 OLMo 2 Furious}},
  journal      = {arXiv preprint arXiv:2501.00656},
  year         = {2025},
  eprint       = {2501.00656},
  archivePrefix= {arXiv},
  note         = {Shorter version accepted to {COLM} 2025},
}

@article{jiang2023mistral,
  author       = {Albert Q. Jiang and Alexandre Sablayrolles and Arthur Mensch and Chris Bamford and
              Devendra Singh Chaplot and Diego de las Casas and Florian Bressand and Gianna Lengyel and
              Guillaume Lample and Lucile Saulnier and L{\'e}lio Renard Lavaud and Marie-Anne Lachaux and
              Pierre Stock and Le Scao, Teven and Thibaut Lavril and Thomas Wang and Timoth{\'e}e Lacroix and
              El Sayed, William},
  title        = {{Mistral 7B}},
  journal      = {arXiv preprint arXiv:2310.06825},
  year         = {2023},
  eprint       = {2310.06825},
  archivePrefix= {arXiv},
}

@misc{graniteteam2024granite,
  author       = {{Granite Team, IBM}},
  title        = {{Granite 3.0 Language Models}},
  year         = {2024},
  month        = oct,
  howpublished = {Technical report},
  url          = {https://github.com/ibm-granite/granite-3.0-language-models/},
}

@article{abdin2024phi4,
  author       = {Marah Abdin and Jyoti Aneja and Harkirat Behl and S{\'e}bastien Bubeck and Ronen Eldan and
              Suriya Gunasekar and Michael Harrison and Russell J. Hewett and Mojan Javaheripi and
              Piero Kauffmann and James R. Lee and Yin Tat Lee and Yuanzhi Li and Weishung Liu and
              Caio C. T. Mendes and Anh Nguyen and Eric Price and Gustavo de Rosa and Olli Saarikivi and
              Adil Salim and Shital Shah and Xin Wang and Rachel Ward and Yue Wu and Dingli Yu and
              Cyril Zhang and Yi Zhang},
  title        = {{Phi-4 Technical Report}},
  journal      = {arXiv preprint arXiv:2412.08905},
  year         = {2024},
  eprint       = {2412.08905},
  archivePrefix= {arXiv},
}

@inproceedings{xiao2024cpack,
  author       = {Shitao Xiao and Zheng Liu and Peitian Zhang and Niklas Muennighoff and Defu Lian and
              Jian-Yun Nie},
  title        = {{C-Pack: Packed Resources For General Chinese Embeddings}},
  booktitle    = {Proceedings of the 47th International ACM SIGIR Conference on Research and Development in Information Retrieval},
  pages        = {641--649},
  publisher    = {ACM},
  year         = {2024},
  eprint       = {2309.07597},
  archivePrefix= {arXiv},
}

@inproceedings{kwon2023efficient,
  author       = {Woosuk Kwon and Zhuohan Li and Siyuan Zhuang and Ying Sheng and Lianmin Zheng and
              Cody Hao Yu and Joseph E. Gonzalez and Hao Zhang and Ion Stoica},
  title        = {{Efficient Memory Management for Large Language Model Serving with PagedAttention}},
  booktitle    = {Proceedings of the 29th Symposium on Operating Systems Principles},
  pages        = {611--626},
  publisher    = {ACM},
  year         = {2023},
  eprint       = {2309.06180},
  archivePrefix= {arXiv},
}

@inproceedings{zhang2018requery,
  author       = {Haotian Zhang and Mustafa Abualsaud and Mark D. Smucker},
  title        = {{A Study of Immediate Requery Behavior in Search}},
  booktitle    = {Proceedings of the 2018 Conference on Human Information Interaction \& Retrieval (CHIIR)},
  pages        = {181--190},
  publisher    = {ACM},
  year         = {2018},
}

@article{farquhar2024detecting,
  author       = {Sebastian Farquhar and Jannik Kossen and Lorenz Kuhn and Yarin Gal},
  title        = {{Detecting hallucinations in large language models using semantic entropy}},
  journal      = {Nature},
  volume       = {630},
  number       = {8017},
  pages        = {625--630},
  year         = {2024},
  doi          = {10.1038/s41586-024-07421-0},
}

@article{sidak1967rectangular,
  author       = {Zbyn{\v{e}}k {\v{S}}id{\'a}k},
  title        = {{Rectangular Confidence Regions for the Means of Multivariate Normal Distributions}},
  journal      = {Journal of the American Statistical Association},
  volume       = {62},
  number       = {318},
  pages        = {626--633},
  doi          = {10.1080/01621459.1967.10482935},
  year         = {1967},
}

@article{chow1970optimum,
  author       = {C. K. Chow},
  title        = {{On Optimum Recognition Error and Reject Tradeoff}},
  journal      = {IEEE Transactions on Information Theory},
  volume       = {16},
  number       = {1},
  pages        = {41--46},
  doi          = {10.1109/TIT.1970.1054406},
  year         = {1970},
}

@book{chow1971great,
  author       = {Yuan Shih Chow and Herbert Robbins and David Siegmund},
  title        = {{Great Expectations: The Theory of Optimal Stopping}},
  publisher    = {Houghton Mifflin},
  year         = {1971},
}

@article{fannjiang2022conformal,
  author       = {Clara Fannjiang and Stephen Bates and Anastasios N. Angelopoulos and Jennifer Listgarten and Michael I. Jordan},
  title        = {{Conformal Prediction under Feedback Covariate Shift for Biomolecular Design}},
  journal      = {Proceedings of the National Academy of Sciences},
  volume       = {119},
  number       = {43},
  pages        = {e2204569119},
  doi          = {10.1073/pnas.2204569119},
  year         = {2022},
}

@article{jin2023selection,
  author       = {Ying Jin and Emmanuel J. Cand{\`e}s},
  title        = {{Selection by Prediction with Conformal p-values}},
  journal      = {Journal of Machine Learning Research},
  volume       = {24},
  number       = {244},
  pages        = {1--41},
  year         = {2023},
  eprint       = {2210.01408},
  archivePrefix= {arXiv},
}

@inproceedings{gibbs2021adaptive,
  author       = {Isaac Gibbs and Emmanuel Cand{\`e}s},
  title        = {{Adaptive Conformal Inference Under Distribution Shift}},
  booktitle    = {Advances in Neural Information Processing Systems},
  volume       = {34},
  pages        = {1660--1672},
  year         = {2021},
  eprint       = {2106.00170},
  archivePrefix= {arXiv},
}

@article{kossen2024semantic,
  author       = {Jannik Kossen and Jiatong Han and Muhammed Razzak and Lisa Schut and Shreshth Malik and Yarin Gal},
  title        = {{Semantic Entropy Probes: Robust and Cheap Hallucination Detection in LLMs}},
  journal      = {arXiv preprint arXiv:2406.15927},
  year         = {2024},
  eprint       = {2406.15927},
  archivePrefix= {arXiv},
}

@inproceedings{azaria2023internal,
  author       = {Amos Azaria and Tom Mitchell},
  title        = {{The Internal State of an LLM Knows When It's Lying}},
  booktitle    = {Findings of the Association for Computational Linguistics: EMNLP 2023},
  pages        = {967--976},
  publisher    = {Association for Computational Linguistics},
  year         = {2023},
}

@article{lee2026hierarchical,
  author       = {Yonghoon Lee and Rina Foygel Barber and Rebecca Willett},
  title        = {{Distribution-Free Inference with Hierarchical Data}},
  journal      = {ACM Journal of Data Science},
  year         = {2026},
  eprint       = {2306.06342},
  archivePrefix= {arXiv},
}

@article{dunn2023distributionfree,
  author       = {Robin Dunn and Larry Wasserman and Aaditya Ramdas},
  title        = {{Distribution-Free Prediction Sets for Two-Layer Hierarchical Models}},
  journal      = {Journal of the American Statistical Association},
  volume       = {118},
  number       = {544},
  pages        = {2491--2502},
  doi          = {10.1080/01621459.2022.2060112},
  year         = {2023},
}

@inproceedings{kamath2020selective,
  author       = {Amita Kamath and Robin Jia and Percy Liang},
  title        = {{Selective Question Answering under Domain Shift}},
  booktitle    = {Proceedings of the 58th Annual Meeting of the Association for Computational Linguistics},
  pages        = {5684--5696},
  publisher    = {Association for Computational Linguistics},
  year         = {2020},
}

@article{qiao2026counterfactual,
  author       = {Xinyu Qiao and Yichen Lin and Kaihong Ji and Xue Wang and Tao Yao},
  title        = {{Counterfactual Online Conformal Prediction Under Adaptive Logging}},
  journal      = {arXiv preprint arXiv:2609.30811},
  year         = {2026},
  eprint       = {2609.30811},
  archivePrefix= {arXiv},
}

@article{hegazy2026valid,
  author       = {Mahmoud Hegazy and Michael I. Jordan and Aymeric Dieuleveut},
  title        = {{Valid Stopping in Adaptive Generator-Verifier Loops}},
  journal      = {arXiv preprint arXiv:2610.06432},
  year         = {2026},
  eprint       = {2610.06432},
  archivePrefix= {arXiv},
}

@inproceedings{davidov2026knowing,
  author       = {Hen Davidov and Nachshon Cohen and Oren Kalinsky and Yaron Fairstein and Guy Kushilevitz and Ram Yazdi and Patrick Rebeschini},
  title        = {{Knowing When to Quit: A Principled Framework for Dynamic Abstention in LLM Reasoning}},
  booktitle    = {Proceedings of the 43rd International Conference on Machine Learning},
  series       = {Proceedings of Machine Learning Research},
  volume       = {306},
  publisher    = {PMLR},
  year         = {2026},
  eprint       = {2604.18419},
  archivePrefix= {arXiv},
}

@article{li2026coins,
  author       = {Wangcheng Li and Nan Qiao and Xu Guo and Wenguang Sun},
  title        = {{COINS: Any-Stage-Valid and Utility-Oriented Sequential Conformal Prediction}},
  journal      = {arXiv preprint arXiv:2609.07112},
  year         = {2026},
  eprint       = {2609.07112},
  archivePrefix= {arXiv},
}

@article{dong2026cic,
  author       = {Sijin Dong and Hiroyuki Shinnou},
  title        = {{Uncertainty-Aware Abstention in Large Language Models with Provable Alignment Guarantees}},
  journal      = {arXiv preprint arXiv:2607.04430},
  year         = {2026},
  eprint       = {2607.04430},
  archivePrefix= {arXiv},
}

@article{lin2026acrcqa,
  author       = {Shufan Lin and Sijin Dong},
  title        = {{Asymptotic Risk Calibration for Selective Question Answering}},
  journal      = {arXiv preprint arXiv:2608.12008},
  year         = {2026},
  eprint       = {2608.12008},
  archivePrefix= {arXiv},
}

@article{wang2025lec,
  author       = {Zhiyuan Wang and Aniri and Tianlong Chen and Yue Zhang and Heng Tao Shen and Xiaoshuang Shi and Kaidi Xu},
  title        = {{LEC: Linear Expectation Constraints for Selection-Conditioned Risk Control in Selective Prediction and Routing Systems}},
  journal      = {arXiv preprint arXiv:2512.01556},
  year         = {2025},
  eprint       = {2512.01556},
  archivePrefix= {arXiv},
}

@article{salem2026hgcrc,
  author       = {Murilo Salem and Lu{\'\i}sa B{\"o}hm and Daniel Pontes and Anderson Ferrugem},
  title        = {{Hierarchical Group-Conditional Conformal Risk Control for Selective Prediction in Language Models}},
  journal      = {arXiv preprint arXiv:2607.24562},
  year         = {2026},
  eprint       = {2607.24562},
  archivePrefix= {arXiv},
}

@article{wang2025coin,
  author       = {Zhiyuan Wang and Jinhao Duan and Qingni Wang and Xiaofeng Zhu and Tianlong Chen and Xiaoshuang Shi and Kaidi Xu},
  title        = {{COIN: Uncertainty-Guarding Selective Question Answering for Foundation Models with Provable Risk Guarantees}},
  journal      = {arXiv preprint arXiv:2506.20178},
  year         = {2025},
  eprint       = {2506.20178},
  archivePrefix= {arXiv},
}

@article{yam2025myface,
  author    = {Yam, Hon Ming and Guo, Zhongliang and Lau, Chun Pong},
  title     = {My face is mine, not yours: Facial protection against diffusion model face swapping},
  journal   = {arXiv preprint arXiv:2505.15336},
  year      = {2025},
}

@article{guo2026artwork,
  author    = {Guo, Zhongliang and Qian, Yifei and Zhao, Shuai and Dong, Junhao and Li, Yanli and Arandjelovi{\'c}, Ognjen and Fang, Lei and Lau, Chun Pong},
  title     = {Artwork protection against unauthorized neural style transfer and aesthetic color distance metric},
  journal   = {Pattern Recognition},
  volume    = {171},
  pages     = {112105},
  year      = {2026}
}

@inproceedings{guo2024laaca,
  author    = {Guo, Zhongliang and Dong, Junhao and Qian, Yifei and Wang, Kaixuan and Li, Weiye and Guo, Ziheng and Wang, Yuheng and Li, Yanli and Arandjelovi{\'c}, Ognjen and Fang, Lei},
  title     = {Artwork Protection Against Neural Style Transfer Using Locally Adaptive Adversarial Color Attack},
  booktitle = {Proceedings of the European Conference on Artificial Intelligence ({ECAI})},
  series    = {Frontiers in Artificial Intelligence and Applications},
  volume    = {392},
  pages     = {1414--1421},
  publisher = {IOS Press},
  year      = {2024}
}

@article{liu2026diffprotect,
  author    = {Liu, Jiang and Lau, Chun Pong and Guo, Zhongliang and Guo, Yuxiang and Wang, Zhaoyang and Chellappa, Rama},
  title     = {{DiffProtect}: Generative adversarial examples using diffusion models for facial privacy protection},
  journal   = {Pattern Recognition},
  volume    = {173},
  pages     = {112780},
  year      = {2026}
}

@article{guo2025pca,
  author    = {Guo, Zhongliang and Lei, Chun Tong and Fang, Lei and Zhao, Shuai and Qian, Yifei and Lin, Jingyu and Wang, Zeyu and Chen, Cunjian and Arandjelovi{\'c}, Ognjen and Lau, Chun Pong},
  title     = {A Gray-Box Attack Against Latent Diffusion Model-Based Image Editing by Posterior Collapse},
  journal   = {IEEE Transactions on Information Forensics and Security},
  volume    = {20},
  pages     = {12918--12933},
  year      = {2025}
}

@article{lin2026priorasskill,
  author    = {Lin, Yan and Sun, Jingyu and Qian, Yifei and Yao, Zhengtao and Wang, Yuxia and Liu, Daizong and Lau, Chun Pong and Guo, Zhongliang and McGough, Stephen},
  title     = {Prior-as-Skill: Remember Outside and Read Inside with On-Policy Self-Distillation for Self-Evolving {VLM} Agents},
  journal   = {arXiv preprint arXiv:2611.15766},
  year      = {2026},
}

@article{qian2026tdcount,
  author    = {Qian, Yifei and Guo, Zhongliang and Lin, Yan and Lei, Chun Tong and Gao, Li and Deng, Bowen and Liu, Daizong and Lau, Chun Pong and Hong, Xiaopeng and Pound, Michael P.},
  title     = {{TDCount}: Thermal-only crowd counting for privacy-conscious deployment},
  journal   = {Pattern Recognition},
  volume    = {183},
  pages     = {115129},
  year      = {2027}
}

@inproceedings{wang2026harmreduction,
  author    = {Wang, Kaixuan and Diao, Chenxin and Jacques, Jason T. and Guo, Zhongliang and Clarke, Loraine and Zhao, Shuai},
  title     = {{HarmReduction}: Benchmarking {LLMs} in Harm Reduction Information Provision to Support People Who Use Drugs},
  booktitle = {Proceedings of the 2026 Conference on Empirical Methods in Natural Language Processing ({EMNLP})},
  pages     = {6382--6400},
  year      = {2026},
}

@article{zhao2026exploring,
  author    = {Zhao, Shuai and Guo, Zhongliang and Xiao, Luwei and Nguyen, Cong-Duy and Jia, Yanhao and Wu, Xiaobao and Luu, Anh Tuan},
  title     = {Exploring backdoor attack and defense algorithms in {LLMs}: Enhancing in-context learning security},
  journal   = {Pattern Recognition},
  volume    = {183},
  pages     = {115005},
  year      = {2027}
}

@article{liu2026agentsurvey,
  author    = {Liu, Daizong and Luo, Tianyao and Huang, Shuwei and Yang, Junyi and Liang, Siyuan and Jia, Xiaojun and Lau, Chun Pong and Dong, Jianfeng and Liu, Yan and Bai, Yang and Chen, Xun and Zhou, Shiji and Arandjelovi{\'c}, Ognjen and Koffas, Stefanos and Guo, Zhongliang and Guan, Runwei and Zhou, Pan and Wang, Zhibo and Qin, Zhan and Du, Bo and Xiong, Hui and Chen, Pin-Yu and Domingo-Ferrer, Josep and Li, Yiming},
  title     = {A survey on {AI} agent security: Reasoning, Acting, and Self-Evolving},
  journal   = {AI Plus},
  volume    = {1},
  number    = {1},
  pages     = {100004-122--100004-143},
  year      = {2026},
}

@inproceedings{liu2026phase,
  author    = {Liu, Daizong and Dong, Junhao and Fang, Xiang and He, Hongyang and Jin, Keyan and Guo, Zhongliang and Qu, Xiaoye and Tang, Keke},
  title     = {Understanding and Exploiting Phase Sensitivity for Attacking Large Vision--Language Models},
  booktitle = {Proceedings of the International Joint Conference on Artificial Intelligence ({IJCAI})},
  pages     = {1424--1432},
  year      = {2026}
}

@article{zhao2026metacognitive,
  author    = {Zhao, Shuai and Guo, Zhongliang and Wu, Xinyi and Wu, Xiaobao and Jia, Yanhao and Xiao, Luwei and Luu, Anh Tuan},
  title     = {Protecting Your Customized {LLM} Systems from Backdoored Instructions with Metacognitive Probing},
  journal   = {IEEE Transactions on Information Forensics and Security},
  volume    = {21},
  pages     = {7110--7124},
  year      = {2026}
}

@article{yang2026pointcloud,
  author    = {Yang, Li and Cai, Xiaowen and Chen, Shuqin and Dong, Junhao and Tang, Keke and Guo, Zhongliang and Liu, Daizong},
  title     = {Rethinking {3D} Point Cloud Adversarial Attacks From Models' Inherent Focus},
  journal   = {Expert Systems with Applications},
  volume    = {332},
  pages     = {133660},
  year      = {2027}
}

@inproceedings{zhou2026posecompass,
  author    = {Zhou, Yanan and Qian, Zhaoyan and Li, Yanli and Yang, Nan and Guo, Zhongliang and Yuan, Dong},
  title     = {{PoseCompass}: Intelligent Synthetic Pose Selection for Visual Localization},
  booktitle = {Proceedings of the IEEE International Conference on Multimedia and Expo ({ICME})},
  year      = {2026},
}

@inproceedings{li2026fedkd,
  author    = {Li, Yuqi and Lin, Xingyou and Li, Yanli and Zhang, Kai and Yang, Chuanguang and Guo, Zhongliang and Gou, Jianping and Huang, Tingwen and Tian, Yingli},
  title     = {Federated Knowledge Distillation for Multi-Model Architectures Lithography Hotspot Detection},
  booktitle = {Proceedings of the IEEE International Conference on Multimedia and Expo ({ICME})},
  year      = {2026},
}

@inproceedings{zhao2026p2p,
  author    = {Zhao, Shuai and Wu, Xinyi and Zhao, Shiqian and Wu, Xiaobao and Guo, Zhongliang and Jia, Yanhao and Luu, Anh Tuan},
  title     = {{P2P}: A poison-to-poison remedy for reliable backdoor defense in {LLMs}},
  booktitle = {Findings of the Association for Computational Linguistics: {ACL} 2026},
  pages     = {12345--12360},
  year      = {2026}
}

@article{ai2026hardlabel,
  author    = {Ai, Nian and Chen, Guangke and Cai, Xiaowen and Guo, Zhongliang and Liu, Daizong and Zhou, Pan and Arandjelovi{\'c}, Ognjen},
  title     = {Attacking hard-label large vision--language models with model-sensitive adversarial patch designs},
  journal   = {Pattern Recognition},
  volume    = {180},
  pages     = {114261},
  year      = {2026}
}

@inproceedings{duan2026gaitprotector,
  author    = {Duan, Huiran and Zhou, Qian and Guo, Zhongliang and Dong, Junhao and Li, Yuqi and Zhao, Guoying and Tian, Yingli},
  title     = {{GaitProtector}: Impersonation-Driven Gait De-Identification via Training-Free Diffusion Latent Optimization},
  booktitle = {Proceedings of the IEEE 20th International Conference on Automatic Face and Gesture Recognition ({FG})},
  pages     = {1--10},
  year      = {2026}
}

@inproceedings{lei2026gazesync,
  author    = {Lei, Yaxiong and Talwar, Rishab and He, Shijing and Gong, Xinya and Wang, Yuheng and Cai, Xudong and Guo, Zhongliang and Ye, Juan},
  title     = {{GazeSync}: A Mobile Eye-Tracking Tool for Analyzing Visual Attention on Dynamically Manipulated Content},
  booktitle = {Extended Abstracts of the 2026 {CHI} Conference on Human Factors in Computing Systems},
  year      = {2026}
}

@article{li2026safetwinnet,
  author    = {Li, Yanli and Zhang, Chenghao and Guo, Zhongliang and Yang, Nan and Yuan, Dong and Ding, Weiping},
  title     = {{SafeTwinNet}: Secure and Adaptive Learning Ecosystems for Digital Twins},
  journal   = {IEEE Communications Standards Magazine},
  year      = {2026}
}

@article{li2026w2sdefense,
  author    = {Li, Yuwen and Wu, Xinyi and Guo, Zhongliang and Xiao, Luwei and Jia, Yanhao and Zhao, Shuai},
  title     = {Backdoor Defense for Large Language Models with Weak-to-Strong Knowledge Distillation},
  journal   = {Pattern Recognition},
  volume    = {175},
  pages     = {113030},
  year      = {2026}
}

@inproceedings{liu2026graybox,
  author    = {Liu, Daizong and Cai, Xiaowen and Dong, Junhao and Guo, Zhongliang and Qu, Xiaoye and Guan, Runwei and Fang, Xiang and Ye, Dengpan},
  title     = {Attacking gray-box large vision-language models with adaptive {SVD}-structured adversarial alignment},
  booktitle = {Proceedings of the International Conference on Machine Learning ({ICML})},
  year      = {2026},
}

@phdthesis{guo2025thesis,
  author    = {Guo, Zhongliang},
  title     = {Building Trustworthy Computer Vision: Adversarial Techniques for Robustness Assessment and Misuse Prevention},
  school    = {The University of St Andrews},
  year      = {2025},
}

@article{hu2025syntactic,
  author    = {Hu, Man and Yang, Yatao and Pan, Deng and Guo, Zhongliang and Xiao, Luwei and Lin, Deyu and Zhao, Shuai},
  title     = {Syntactic paraphrase-based synthetic data generation for backdoor attacks against {Chinese} language models},
  journal   = {Information Fusion},
  volume    = {124},
  pages     = {103376},
  year      = {2025},
}

@article{li2025guardfed,
  author    = {Li, Yanli and Zhou, Yanan and Guo, Zhongliang and Yang, Nan and Zhang, Yuning and Chen, Huaming and Yuan, Dong and Ding, Weiping and Pedrycz, Witold},
  title     = {{GuardFed}: A Trustworthy Federated Learning Framework Against Dual-Facet Attacks},
  journal   = {arXiv preprint arXiv:2511.09294},
  year      = {2025},
}

@article{guo2025beyond,
  author    = {Guo, Zhongliang and Qian, Yifei and Li, Yanli and Li, Weiye and Lei, Chun Tong and Zhao, Shuai and Fang, Lei and Arandjelovi{\'c}, Ognjen and Lau, Chun Pong},
  title     = {Beyond vulnerabilities: A survey of adversarial attacks as both threats and defenses in computer vision systems},
  journal   = {arXiv preprint arXiv:2508.01845},
  year      = {2025},
}

@article{li2025fairseg,
  author    = {Li, Yuqi and Li, Yanli and Zhang, Kai and Zhang, Fuyuan and Yang, Chuanguang and Guo, Zhongliang and Ding, Weiping and Huang, Tingwen},
  title     = {Achieving fair medical image segmentation in foundation models with adversarial visual prompt tuning},
  journal   = {Information Sciences},
  volume    = {720},
  pages     = {122501},
  year      = {2025}
}

@article{zhao2025roptester,
  author    = {Zhao, Shuai and Zhang, Yulin and Xiao, Luwei and Wu, Xinyi and Jia, Yanhao and Guo, Zhongliang and Wu, Xiaobao and Nguyen, Cong-Duy and Zhang, Guoming and Luu, Anh Tuan},
  title     = {{Affective-ROPTester}: Capability and Bias Analysis of {LLMs} in Predicting Retinopathy of Prematurity},
  journal   = {IEEE Transactions on Affective Computing},
  year      = {2025}
}

@article{lei2025transferable,
  author    = {Lei, Chun Tong and Guo, Zhongliang and Lee, Hon Chung and Duong, Minh Quoc and Lau, Chun Pong},
  title     = {Towards more transferable adversarial attack in black-box manner},
  journal   = {arXiv preprint arXiv:2505.18097},
  year      = {2025},
}

@article{li2025flsurvey,
  author    = {Li, Yanli and Guo, Zhongliang and Yang, Nan and Chen, Huaming and Yuan, Dong and Ding, Weiping},
  title     = {Threats and Defenses in the Federated Learning Life Cycle: A Comprehensive Survey and Challenges},
  journal   = {IEEE Transactions on Neural Networks and Learning Systems},
  volume    = {36},
  number    = {9},
  pages     = {15643--15663},
  year      = {2025}
}

@article{qian2025perspective,
  author    = {Qian, Yifei and Zhang, Liangfei and Guo, Zhongliang and Hong, Xiaopeng and Arandjelovi{\'c}, Ognjen and Donovan, Carl R.},
  title     = {Perspective-assisted prototype-based learning for semi-supervised crowd counting},
  journal   = {Pattern Recognition},
  volume    = {158},
  pages     = {111073},
  year      = {2025}
}

@inproceedings{qian2025t2icount,
  author    = {Qian, Yifei and Guo, Zhongliang and Deng, Bowen and Lei, Chun Tong and Zhao, Shuai and Lau, Chun Pong and Hong, Xiaopeng and Pound, Michael P.},
  title     = {{T2ICount}: Enhancing Cross-modal Understanding for Zero-Shot Counting},
  booktitle = {Proceedings of the {IEEE/CVF} Conference on Computer Vision and Pattern Recognition ({CVPR})},
  pages     = {25336--25345},
  year      = {2025},
}

@inproceedings{lei2025instant,
  author    = {Lei, Chun Tong and Yam, Hon Ming and Guo, Zhongliang and Qian, Yifei and Lau, Chun Pong},
  title     = {Instant adversarial purification with adversarial consistency distillation},
  booktitle = {Proceedings of the {IEEE/CVF} Conference on Computer Vision and Pattern Recognition ({CVPR})},
  pages     = {24331--24340},
  year      = {2025},
}

@article{zhao2025backdoorsurvey,
  author    = {Zhao, Shuai and Jia, Meihuizi and Guo, Zhongliang and Gan, Leilei and Xu, Xiaoyu and Wu, Xiaobao and Fu, Jie and Feng, Yichao and Pan, Fengjun and Luu, Anh Tuan},
  title     = {A Survey of Recent Backdoor Attacks and Defenses in Large Language Models},
  journal   = {Transactions on Machine Learning Research},
  year      = {2025}
}

@article{guo2026affect,
  title={Affect-Preserving Diffusion Perturbations for Trustworthy Affective Computing},
  author={Guo, Zhongliang and Lin, Yan and Lei, Chun Tong and Qian, Yifei and Zhao, Shuai and Zhang, Liangfei and Liu, Daizong and Fang, Lei and Arandjelovi, Ognjen and Lau, Chun Pong and others},
  journal={IEEE Transactions on Affective Computing},
  year={2026},
  publisher={IEEE}
}

@article{zhao2024weaktostrong,
  author    = {Zhao, Shuai and Gan, Leilei and Guo, Zhongliang and Wu, Xiaobao and Xiao, Luwei and Xu, Xiaoyu and Nguyen, Cong-Duy and Luu, Anh Tuan},
  title     = {Weak-to-strong backdoor attack for large language models},
  journal   = {arXiv preprint arXiv:2409.17946},
  year      = {2024},
}

@inproceedings{guo2024signature,
  author    = {Guo, Zhongliang and Li, Weiye and Qian, Yifei and Arandjelovi{\'c}, Ognjen and Fang, Lei},
  title     = {A White-Box False Positive Adversarial Attack Method on Contrastive Loss Based Offline Handwritten Signature Verification Models},
  booktitle = {Proceedings of the International Conference on Artificial Intelligence and Statistics ({AISTATS})},
  pages     = {901--909},
  year      = {2024},
}

@article{qian2024semisupervised,
  author    = {Qian, Yifei and Hong, Xiaopeng and Guo, Zhongliang and Arandjelovi{\'c}, Ognjen and Donovan, Carl R.},
  title     = {Semi-Supervised Crowd Counting with Contextual Modeling: Facilitating Holistic Understanding of Crowd Scenes},
  journal   = {IEEE Transactions on Circuits and Systems for Video Technology},
  volume    = {34},
  number    = {9},
  pages     = {8230--8241},
  year      = {2024}
}

@article{guo2023siamese,
  author    = {Guo, Zhongliang and Arandjelovi{\'c}, Ognjen and Reid, David and Lei, Yaxiong and B{\"u}ttner, Jochen},
  title     = {A {Siamese} Transformer Network for Zero-Shot Ancient Coin Classification},
  journal   = {Journal of Imaging},
  volume    = {9},
  number    = {6},
  pages     = {107},
  year      = {2023},
}

@article{guo2026protective,
  title={Protective Perturbations Must Survive the Resize: Scale-Robust Image Immunization against Malicious Editing},
  author={Guo, Zhongliang and Lin, Yan and Qian, Yifei and Liu, Daizong and Arandjelovi{\'c}, Ognjen and Dong, Jianfeng and Lau, Chun Pong},
  journal={arXiv preprint arXiv:2610.07464},
  year={2026}
}

@article{lin2026agentic,
  title={Agentic-Level Adversarial Purification: Revisiting Diffusion Purifiers on Native-Resolution Agentic Inputs},
  author={Lin, Yan and Guo, Zhongliang and Lin, Jingyu and Liu, Daizong},
  journal={arXiv preprint arXiv:2611.34181},
  year={2026}
}

@article{guo2026solo,
  title={SOLO: Towards Sample-Faithful and Detectable LLM Watermarking under Repeated Sampling via Content-Anchored Single-Owner Contexts},
  author={Guo, Zhongliang and Lin, Yan and Qian, Yifei and Zhao, Shuai and Xiao, Luwei and Liu, Daizong and Lau, Chun Pong},
  journal={arXiv preprint arXiv:2611.34190},
  year={2026}
}

@article{zhao2024breaking,
  title={Breaking peft limitations: Leveraging weak-to-strong knowledge transfer for backdoor attacks in llms},
  author={Zhao, Shuai and Gan, Leilei and Guo, Zhongliang and Wu, Xiaobao and Jia, Yanhao and Xiao, Luwei and Nguyen, Cong-Duy and Tuan, Luu Anh},
  journal={arXiv preprint arXiv:2409.17946},
  year={2024}
}

@article{wang2025hripbench,
  title={Hripbench: Benchmarking llms in harm reduction information provision to support people who use drugs},
  author={Wang, Kaixuan and Diao, Chenxin and Jacques, Jason T and Guo, Zhongliang and Zhao, Shuai},
  journal={arXiv preprint arXiv:2507.21815},
  year={2025}
}

\label{body-end}
\end{document}